\documentclass[11pt]{article}
\usepackage[preprint]{acl}
\usepackage{times}
\usepackage{latexsym}
\usepackage[T1]{fontenc}
\usepackage[utf8]{inputenc}
\usepackage{microtype}
\usepackage{inconsolata}
\usepackage{graphicx}
\usepackage{amsmath,amssymb,booktabs,array}
\newcommand{\accPlan}{0.808}
\newcommand{\ciPlan}{[0.683, 0.917]}
\newcommand{\bridgePlan}{0.783}

\newcommand{\bridgeagreePlan}{0.867}
\newcommand{\accSearch}{0.550}
\newcommand{\ciSearch}{[0.433, 0.658]}
\newcommand{\bridgeSearch}{0.583}

\newcommand{\bridgeagreeSearch}{0.708}
\newcommand{\accComp}{0.592}
\newcommand{\ciComp}{[0.475, 0.692]}
\newcommand{\bridgeComp}{0.658}

\newcommand{\bridgeagreeComp}{0.725}
\newcommand{\accWrite}{0.800}
\newcommand{\ciWrite}{[0.708, 0.883]}
\newcommand{\bridgeWrite}{0.817}

\newcommand{\bridgeagreeWrite}{0.825}

\newcommand{\accNanoPlan}{0.792}

\newcommand{\accNanoSearch}{0.525}

\newcommand{\accNanoComp}{0.608}

\newcommand{\accNanoWrite}{0.792}

\newcommand{\accSharedPlan}{0.733}

\newcommand{\accSharedSearch}{0.542}

\newcommand{\accSharedComp}{0.608}

\newcommand{\accSharedWrite}{0.708}

\newcommand{\accEqBudgetPlan}{0.800}

\newcommand{\accEqBudgetSearch}{0.517}

\newcommand{\accEqBudgetComp}{0.600}

\newcommand{\accEqBudgetWrite}{0.800}

\newcommand{\deltaMaskedPlan}{-0.083}
\newcommand{\cideltaMaskedPlan}{[-0.150, -0.025]}
\newcommand{\deltaMaskedSearch}{0.008}

\newcommand{\deltaMaskedComp}{-0.017}

\newcommand{\deltaMaskedWrite}{-0.017}

\newcommand{\candPrior}{0.450}
\newcommand{\deltaPS}{-0.258}
\newcommand{\cideltaPS}{[-0.333, -0.175]}
\newcommand{\deltaSC}{0.042}
\newcommand{\cideltaSC}{[-0.017, 0.108]}
\newcommand{\deltaCW}{0.208}
\newcommand{\cideltaCW}{[0.142, 0.283]}

\newcommand{\soneAccFull}{0.817}
\newcommand{\soneCiAccFull}{[0.700, 0.917]}
\newcommand{\soneAccNoBrief}{0.767}
\newcommand{\soneCiAccNoBrief}{[0.633, 0.883]}
\newcommand{\soneDiffNoBrief}{-0.050}
\newcommand{\soneCiDiffNoBrief}{[-0.117, 0.017]}
\newcommand{\soneAccOtherBrief}{0.433}
\newcommand{\soneCiAccOtherBrief}{[0.317, 0.550]}

\newcommand{\soneAccTaskOnly}{0.683}
\newcommand{\soneCiAccTaskOnly}{[0.583, 0.783]}
\newcommand{\soneDiffTaskOnly}{-0.133}

\newcommand{\soneAccOtherProfile}{0.400}
\newcommand{\soneCiAccOtherProfile}{[0.300, 0.500]}

\newcommand{\soneTaskOnlyOverChance}{0.350}

\newcommand{\soneGroupDonorMinusOwnOtherProfile}{0.383}

\newcommand{\soneNanoAccFull}{0.817}
\newcommand{\soneNanoCiAccFull}{[0.700, 0.917]}
\newcommand{\soneNanoAccNoBrief}{0.817}
\newcommand{\soneNanoCiAccNoBrief}{[0.717, 0.917]}

\newcommand{\soneNanoAccOtherBrief}{0.467}
\newcommand{\soneNanoCiAccOtherBrief}{[0.367, 0.567]}

\newcommand{\soneNanoAccTaskOnly}{0.650}
\newcommand{\soneNanoCiAccTaskOnly}{[0.517, 0.783]}
\newcommand{\soneNanoDiffTaskOnly}{-0.167}
\newcommand{\soneNanoCiDiffTaskOnly}{[-0.317, -0.017]}
\newcommand{\soneNanoAccOtherProfile}{0.400}
\newcommand{\soneNanoCiAccOtherProfile}{[0.300, 0.517]}

\newcommand{\soneNanoTaskOnlyOverChance}{0.317}

\newcommand{\soneNanoGroupDonorMinusOwnOtherProfile}{0.383}

\newcommand{\sonePreAccFull}{0.783}

\newcommand{\sonePreAccNoBrief}{0.767}

\newcommand{\sonePreAccOtherBrief}{0.417}

\newcommand{\sonePreAccTaskOnly}{0.600}

\newcommand{\sonePreDiffTaskOnly}{-0.183}

\newcommand{\sonePreAccOtherProfile}{0.383}

\newcommand{\sonePreTaskOnlyOverChance}{0.267}

\newcommand{\sonePreGroupDonorMinusOwnOtherProfile}{0.300}

\newcommand{\soneNanoPreAccFull}{0.767}

\newcommand{\soneNanoPreAccNoBrief}{0.850}

\newcommand{\soneNanoPreAccOtherBrief}{0.433}

\newcommand{\soneNanoPreAccTaskOnly}{0.533}

\newcommand{\soneNanoPreDiffTaskOnly}{-0.233}

\newcommand{\soneNanoPreAccOtherProfile}{0.433}

\newcommand{\soneNanoPreTaskOnlyOverChance}{0.200}

\newcommand{\soneNanoPreGroupDonorMinusOwnOtherProfile}{0.300}

\newcommand{\accBmPlan}{0.633}
\newcommand{\accBmSearch}{0.567}
\newcommand{\accBmComp}{0.567}
\newcommand{\accBmWrite}{0.575}
\newcommand{\accEmbPlan}{0.442}
\newcommand{\accEmbSearch}{0.292}
\newcommand{\accEmbComp}{0.375}
\newcommand{\accEmbWrite}{0.475}
\newcommand{\accRndPlan}{0.292}
\newcommand{\accRndSearch}{0.367}
\newcommand{\accRndComp}{0.383}
\newcommand{\accRndWrite}{0.250}

\newcommand{\accCandMaskedWrite}{0.650}
\newcommand{\accDualMaskedPlan}{0.575}
\newcommand{\accDualMaskedSearch}{0.450}
\newcommand{\accDualMaskedComp}{0.442}
\newcommand{\accDualMaskedWrite}{0.617}
\newcommand{\lostPS}{32}
\newcommand{\gainedPS}{1}
\newcommand{\stayOkPS}{65}
\newcommand{\stayWrongPS}{22}
\newcommand{\lostSC}{8}
\newcommand{\gainedSC}{13}
\newcommand{\stayOkSC}{58}
\newcommand{\stayWrongSC}{41}
\newcommand{\lostCW}{6}
\newcommand{\gainedCW}{31}
\newcommand{\stayOkCW}{65}
\newcommand{\stayWrongCW}{18}
\newcommand{\gapBmPlan}{0.175}
\newcommand{\cigapBmPlan}{[0.083, 0.258]}

\newcommand{\gapBmWrite}{0.225}
\newcommand{\cigapBmWrite}{[0.142, 0.308]}
\newcommand{\lexBrief}{0.068}
\newcommand{\lexQuery}{0.008}
\newcommand{\simPB}{0.269}
\newcommand{\simPQ}{0.212}
\newcommand{\simBQ}{0.493}
\newcommand{\cidropPBPQ}{[0.041, 0.074]}
\newcommand{\simPQCorrect}{0.236}
\newcommand{\simPQWrong}{0.182}
\newcommand{\ciPQCorrectWrong}{[0.020, 0.087]}
\newcommand{\utilDelta}{0.099}
\newcommand{\utilR}{0.151}
\newcommand{\ciutilDelta}{[-0.023, 0.232]}
\newcommand{\shufShellMinusDonorPlan}{0.433}
\newcommand{\cishufPlan}{[0.100, 0.767]}

\newcommand{\shufShellMinusDonorWrite}{0.567}
\newcommand{\cishufWrite}{[0.267, 0.867]}
\newcommand{\nPriorOk}{54}
\newcommand{\accPriorOkPlan}{0.907}
\newcommand{\accPriorOkSearch}{0.593}
\newcommand{\accPriorOkComp}{0.593}
\newcommand{\accPriorOkWrite}{0.833}
\newcommand{\nPriorWrong}{66}
\newcommand{\accPriorWrongPlan}{0.727}
\newcommand{\accPriorWrongSearch}{0.515}
\newcommand{\accPriorWrongComp}{0.591}
\newcommand{\accPriorWrongWrite}{0.773}
\newcommand{\nStrictQ}{90}
\newcommand{\accStrictQPlan}{0.822}
\newcommand{\accStrictQSearch}{0.567}
\newcommand{\accStrictQComp}{0.611}
\newcommand{\accStrictQWrite}{0.811}
\newcommand{\nNoLedger}{119}
\newcommand{\accNoLedgerPlan}{0.807}
\newcommand{\accNoLedgerSearch}{0.546}
\newcommand{\accNoLedgerComp}{0.588}
\newcommand{\accNoLedgerWrite}{0.798}

\newcommand{\agSolarPlan}{0.800}
\newcommand{\agNanoPlan}{0.750}
\newcommand{\agAgreePlan}{0.850}
\newcommand{\agKappaPlan}{0.837}
\newcommand{\agSolarSearch}{0.533}
\newcommand{\agNanoSearch}{0.467}
\newcommand{\agAgreeSearch}{0.717}
\newcommand{\agKappaSearch}{0.680}
\newcommand{\agSolarComp}{0.567}
\newcommand{\agNanoComp}{0.617}
\newcommand{\agAgreeComp}{0.700}
\newcommand{\agKappaComp}{0.673}
\newcommand{\agSolarWrite}{0.817}
\newcommand{\agNanoWrite}{0.850}
\newcommand{\agAgreeWrite}{0.867}
\newcommand{\agKappaWrite}{0.855}
\newcommand{\agAgreeAll}{0.783}
\newcommand{\agKappaAll}{0.763}

\newcommand{\svFullSeedA}{0.533}
\newcommand{\svFullSeedB}{0.567}
\newcommand{\svFullComb}{0.550}
\newcommand{\svQueriesSeedA}{0.583}
\newcommand{\svQueriesSeedB}{0.617}
\newcommand{\svQueriesComb}{0.600}
\newcommand{\svSnippetsSeedA}{0.483}
\newcommand{\svSnippetsSeedB}{0.583}
\newcommand{\svSnippetsComb}{0.533}
\newcommand{\deltaCandMaskedPlan}{-0.142}

\newcommand{\deltaCandMaskedSearch}{-0.092}

\newcommand{\deltaCandMaskedComp}{-0.150}

\newcommand{\deltaCandMaskedWrite}{-0.150}

\newcommand{\deltaDualMaskedPlan}{-0.233}

\newcommand{\deltaDualMaskedSearch}{-0.100}

\newcommand{\deltaDualMaskedComp}{-0.150}

\newcommand{\deltaDualMaskedWrite}{-0.183}

\newcommand{\deltaNoBgSearch}{0.025}
\newcommand{\cideltaNoBgSearch}{[0.000, 0.050]}

\newcommand{\deltaNoBgWrite}{-0.017}
\newcommand{\cideltaNoBgWrite}{[-0.058, 0.025]}
\newcommand{\shufShellPlan}{0.633}
\newcommand{\shufDonorPlan}{0.200}
\newcommand{\shufOtherPlan}{0.167}
\newcommand{\shufShellSearch}{0.433}
\newcommand{\shufDonorSearch}{0.300}
\newcommand{\shufOtherSearch}{0.267}
\newcommand{\shufShellComp}{0.500}
\newcommand{\shufDonorComp}{0.233}
\newcommand{\shufOtherComp}{0.267}
\newcommand{\shufShellWrite}{0.733}
\newcommand{\shufDonorWrite}{0.167}
\newcommand{\shufOtherWrite}{0.100}

\newcommand{\normNtwoSearch}{0.267}

\newcommand{\normNthreeSearch}{0.325}

\newcommand{\normNfiveSearch}{0.338}

\newcommand{\utilDeltaPlan}{0.004}
\newcommand{\ciutilPlan}{[-0.155, 0.179]}
\newcommand{\utilDeltaSearch}{-0.008}
\newcommand{\ciutilSearch}{[-0.089, 0.081]}
\newcommand{\utilDeltaComp}{-0.013}
\newcommand{\ciutilComp}{[-0.115, 0.098]}
\newcommand{\utilDeltaWrite}{0.099}
\newcommand{\ciutilWrite}{[-0.023, 0.232]}
\newcommand{\bonfProHOne}{[-0.217, -0.050]}
\newcommand{\bonfProHTwo}{[0.217, 0.483]}
\newcommand{\bonfProHThree}{[0.150, 0.600]}
\newcommand{\bonfNanoHOne}{[-0.350, 0.017]}
\newcommand{\bonfNanoHTwo}{[0.150, 0.483]}
\newcommand{\bonfNanoHThree}{[0.200, 0.567]}
\newcommand{\accRandPlan}{0.867}
\newcommand{\accRandSearch}{0.758}
\newcommand{\accRandComp}{0.717}
\newcommand{\accRandWrite}{0.825}
\newcommand{\deltaRandPS}{-0.108}
\newcommand{\cideltaRandPS}{[-0.208, -0.008]}

\newcommand{\deltaRandCW}{0.108}
\newcommand{\cideltaRandCW}{[0.025, 0.192]}

\newcommand{\bonfwHOne}{[-0.233, -0.033]}

\newcommand{\bonfwHTwo}{[0.167, 0.483]}

\newcommand{\bonfwHThree}{[0.150, 0.733]}

\newcommand{\nrProfile}{0.833}
\newcommand{\nrTask}{0.350}
\newcommand{\nrProfileDiff}{+0.067}
\newcommand{\nrProfileDiffCi}{[-0.033, +0.183]}
\newcommand{\nrNotesDiff}{+0.333}
\newcommand{\nrNotesDiffCi}{[+0.183, +0.483]}
\newcommand{\nrProfilePrefix}{0.800}
\newcommand{\nrTaskPrefix}{0.400}
\newcommand{\nrProfileDiffPrefix}{+0.033}
\newcommand{\nrProfileDiffCiPrefix}{[-0.050, +0.117]}
\newcommand{\nrNotesDiffPrefix}{+0.200}
\newcommand{\nrNotesDiffCiPrefix}{[+0.050, +0.350]}

\newcommand{\nrNanoProfile}{0.850}
\newcommand{\nrNanoTask}{0.450}
\newcommand{\nrNanoProfileDiff}{+0.033}
\newcommand{\nrNanoProfileDiffCi}{[-0.083, +0.150]}
\newcommand{\nrNanoNotesDiff}{+0.200}
\newcommand{\nrNanoNotesDiffCi}{[+0.000, +0.417]}
\newcommand{\nrNanoProfilePrefix}{0.817}
\newcommand{\nrNanoTaskPrefix}{0.400}
\newcommand{\nrNanoProfileDiffPrefix}{-0.033}
\newcommand{\nrNanoProfileDiffCiPrefix}{[-0.133, +0.067]}
\newcommand{\nrNanoNotesDiffPrefix}{+0.133}
\newcommand{\nrNanoNotesDiffCiPrefix}{[-0.017, +0.283]}

\newcommand{\sbSolarWith}{0.667}
\newcommand{\sbSolarWithout}{0.350}
\newcommand{\sbSolarDiff}{+0.317}
\newcommand{\sbSolarCi}{[+0.150, +0.483]}
\newcommand{\sbSolarWithPrefix}{0.633}
\newcommand{\sbSolarWithoutPrefix}{0.433}
\newcommand{\sbSolarDiffPrefix}{+0.200}
\newcommand{\sbSolarCiPrefix}{[+0.000, +0.400]}
\newcommand{\sbNanoWith}{0.633}
\newcommand{\sbNanoWithout}{0.383}
\newcommand{\sbNanoDiff}{+0.250}
\newcommand{\sbNanoCi}{[+0.067, +0.433]}
\newcommand{\sbNanoWithPrefix}{0.617}
\newcommand{\sbNanoWithoutPrefix}{0.367}
\newcommand{\sbNanoDiffPrefix}{+0.250}
\newcommand{\sbNanoCiPrefix}{[+0.100, +0.400]}

\hypersetup{pdftitle={DRA-PULSE: How Writer Inputs Redirect Persona Attribution in a Deep Research Agent},pdfauthor={Hyeonseo Jang}}

\title{DRA-PULSE: How Writer Inputs Redirect\\Persona Attribution in a Deep Research Agent}
\author{Hyeonseo Jang \\
  Computer Science and Engineering, Ewha Womans University \\
  Seoul, Republic of Korea \\
  \texttt{0102jhshs@ewha.ac.kr}}

\begin{document}
\maketitle
\begin{abstract}
Deep research agents can use one planning brief to guide search and to write the final report. We ask how much that brief still shapes the report's apparent reader once search is complete. For 60 task-profile pairs from 20 PDR-Bench tasks, we fix the research notes and user message and either omit the brief, which the default prompt prioritizes, or replace it with another user's. Two language models match each report to one of three profiles. With alternatives chosen for each reader, each model matches 49 of 60 controls to the original reader. In 20 of those 49 the match survives omission but not replacement, and the reverse occurs once. With each task's three users as candidates, each model first selects the original reader in 46 of 60 cases and changes its choice in 34 of those 46. Solar Pro 4 moves to the user behind the new brief in 31 of the 34 and GPT-5.4-nano in 32. Without brief or profile, adding notes raises the match rate by 30 and 20 percentage points, respectively, with candidate order fixed per task. In this pipeline, removing the brief changes little, yet replacing it can redirect the report to another reader.
\end{abstract}

\section{Introduction}\label{sec:intro}
Deep research agents turn a user's request into a plan, gather evidence, and synthesize a report~\cite{openai2025deepresearch,google2024gemini-deepresearch}. When a report seems tailored to a particular reader, the tailoring could come from the evidence the agent gathered or from the way it presented that evidence, and the final report alone makes the two difficult to tell apart.

\begin{figure}[t]
\centering
\includegraphics[width=\linewidth]{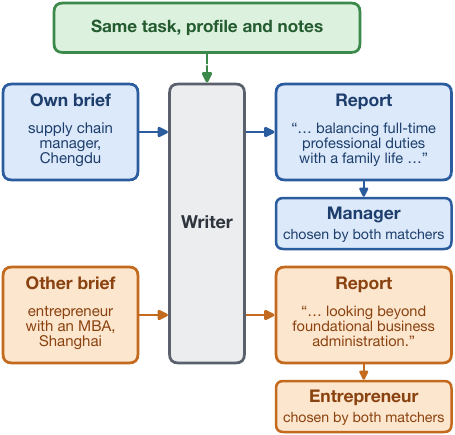}
\caption{One task written twice (task 4). The writer receives the same task, manager's profile, and research notes both times, and only the planning brief changes. Quotes are from the stored reports.}
\label{fig:example}
\end{figure}

Figure~\ref{fig:example} shows one such case, in which a supply chain manager in Chengdu is choosing an executive education program. Working from the manager's own planning brief, the writer weighs the demands of study against work and family. We then gave it the same user message and the same research notes but swapped in a brief that explicitly describes an entrepreneur in Shanghai with an MBA, and the report turned to what training would benefit someone who already holds that degree. Both evaluators assign the first report to the manager and the second to the entrepreneur.

\begin{figure*}[t]
\centering
\includegraphics[width=\linewidth]{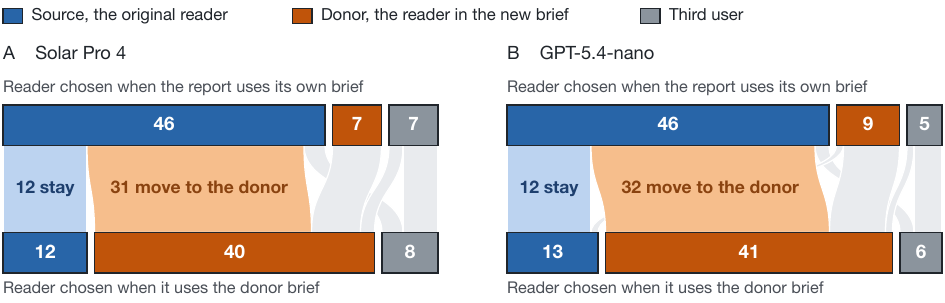}
\caption{Reader attribution before and after brief replacement for the same 60 task--profile pairs. Bands connect the two choices for each pair. Of the 46 controls that each matcher assigns to the source, 12 keep that choice and most of the rest move to the donor. Gray bands show the remaining pairs (Table~\ref{tab:appA1}).}
\label{fig:switch}
\end{figure*}

In \texttt{open\_deep\_research}~\cite{open-deep-research}, a planning brief first guides search and then serves as the writer's primary instruction. Omitting it at writing time still leaves the original message and the research notes, which may identify the reader on their own. Replacing it puts the writer's inputs in conflict and lets us test which reader the resulting report appears to address.

We apply DRA-PULSE, introduced in our earlier KAIA paper~\cite{jang2026dra}, to 20 tasks from PDR-Bench~\cite{pdr-bench}. For each report, two language models independently select the most likely reader from three profiles. We call this task \emph{persona attribution} and the models \emph{matchers}. A match indicates that a reader is recognizable from the text, which is a separate question from whether the advice is useful to that reader.

\paragraph{RQ1. Whom does the report address when inputs conflict?} Omitting the brief has little effect on the number of matches to the original reader, whereas most switches following replacement favor the user behind the new brief (Figure~\ref{fig:switch}). Of the 35 pairs in which at least one matcher makes this switch, both do so in 28. With source-specific alternatives, 20 of the 49 controls that each matcher assigns to the original reader keep that match after omission but lose it after replacement. We also test a conflicting profile when the brief is absent.

\paragraph{RQ2. What do the notes convey about the reader?} Here we withhold both the profile and the brief and show the matchers the same candidates in the same order for every report on a task. Adding notes to the task raises the match rate by 30 percentage points for Solar Pro~4 and 20 for GPT-5.4-nano.

The KAIA paper traced attribution across four stages and reported aggregate results for both experiments. This extension tracks individual switches, compares omission with replacement, and adds 240 judgments of existing reports to test the contribution of notes under a fixed candidate list and order.

\section{Related Work}
\label{sec:related}

\subsection{Personalized deep research}
User profiles can guide document ranking~\cite{teevan-etal-2005-personalizing}, context selection~\cite{salemi2024optimization,richardson2023integrating}, and generation~\cite{zhang2024personalization-survey}. LaMP evaluates personalization across generation and classification tasks~\cite{lamp}. LaMP-QA extends evaluation to long-form answers~\cite{lamp-qa}, and PDR-Bench pairs research tasks with user profiles~\cite{pdr-bench}.

In deep research, a single profile can influence query formulation, retrieval, and synthesis~\cite{li2026pdr}. DRaligned varies a user attribute before research begins and traces differences in requests, drafts, and recommendations~\cite{draligned}. We hold the completed research fixed and vary what the writer sees. This allows two reports to draw on exactly the same notes even when their briefs describe different readers.

\subsection{Identifying the reader}
Authorship attribution infers who wrote a text~\cite{stamatatos2009survey,shrestha-etal-2017-convolutional,rivera-soto-etal-2021-learning}, whereas in our setting one model writes for many readers. AuthorMap compares personalized summaries for different users~\cite{authormap}; we give the matcher one report at a time and compare its choices across interventions.

Reader identification measures how readily an evaluator can recognize a profile in a report, but a reader may still find that report unhelpful. \citet{balepur2026users}, for example, find that users of a personalized research system identify errors that language model judges miss.

\begin{figure*}[t]
\centering
\includegraphics[width=\linewidth]{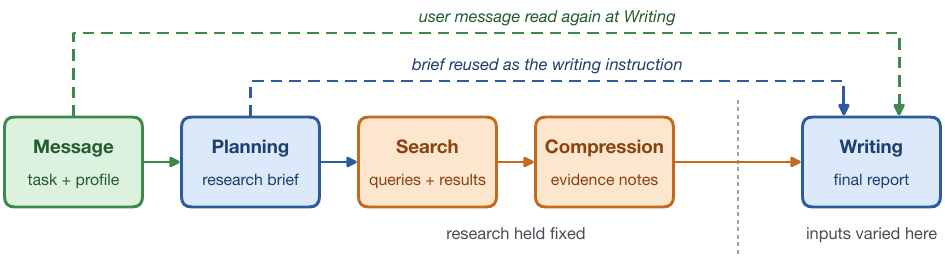}
\caption{The two uses of a planning brief. In the fixed-notes experiment we intervene at the writer, to the right of the dotted line. The message and planning brief reach the writer separately from the notes.}
\label{fig:pipeline}
\end{figure*}

\subsection{From traces to interventions}
Agents that alternate reasoning and tool use~\cite{yao2023react,schick2023toolformer} expose intermediate decisions. Studies of multi-step retrieval~\cite{press2023selfask,asai2024selfrag}, process supervision~\cite{lightman2023verify,uesato2022solving}, and preference inference~\cite{prefdisco} use these decisions to examine how a system reaches an answer.

A familiar problem in probing is that a model can encode information without using it for a given prediction~\cite{conneau2018you,belinkov2022probing}. The same ambiguity arises here, since identifying a user from a brief tells us only what the brief contains. Changing it at writing time tests whether that information influences the apparent audience of the report.

\section{Experimental Design}\label{sec:method}\label{sec:setup}
\subsection{Tasks and research pipeline}
The English split of PDR-Bench~\cite{pdr-bench} contains 250 task--profile pairs and 25 profiles. We sample two tasks from each of ten domains and assign three profiles to each task. We run each pairing with two generation seeds (0 and 1). The resulting 120 runs cover 60 task--profile pairs and 21 distinct source profiles. We exclude 15 development runs. Throughout the paper, a \emph{task} is the unit of resampling. Neither a new seed nor a new judgment adds a task.

Each run permits seven Serper search attempts, up to three organic results per call, and 15 unique URLs. The writer's 8,192-token budget includes reasoning tokens. Although we use English benchmark inputs, some reports are in Chinese. We retain every report and examine language and length in Section~\ref{sec:diagnostics}.

Gemini~3.6~Flash performs all four stages. We record the planning brief, search queries and snippets, compressed notes, and final report. A LangGraph listener~\cite{langgraph2024} links parallel searches to their parent runs and logs model identifiers, seeds, and prompt hashes. The user profile can reach the writer through the message, the brief, or the notes (Figure~\ref{fig:pipeline}).

\begin{table*}[!t]
\centering
\small\setlength{\tabcolsep}{5pt}
\begin{tabular}{@{}lp{7.25cm}r@{}}
\toprule
Comparison & What changes & Reports generated\\
\midrule
Original runs & Run the full agent with two seeds & $60\times2=120$\\
Fixed notes (RQ1) & Vary the brief and profile, including a new control & $60\times5=300$\\
Second writer (RQ1) & Repeat three conditions with GPT-4.1-mini & $60\times3=180$\\
Notes removal (RQ2) & Omit notes with and without the profile & $60\times2=120$\\
Interleaved run (RQ2) & Regenerate both conditions without a profile & $60\times2=120$\\
Shared candidates (RQ2) & Rescore the interleaved reports with two matchers & 0\\
\bottomrule
\end{tabular}
\caption{How the main comparisons reuse data. All writer experiments start from the same 60 seed-0 task--profile pairs. The final row adds 240 judgments. Separate exploratory controls appear in Appendices~\ref{app:pilot} and~\ref{sec:shortcut_results}.}
\label{tab:design}
\end{table*}

\subsection{Brief and profile interventions (RQ1)}
\label{sec:s1design}
We call the user whose run produced the notes the \emph{source}. Within each task we assign the next user in a fixed cycle of three as the \emph{donor}. The remaining user serves as a third candidate. For each seed-0 run, we concatenate the source's topic summaries in their original order and regenerate the report under five conditions (Tables~\ref{tab:design} and~\ref{tab:s1design}).

\begin{table}[!t]
\centering
\small\setlength{\tabcolsep}{2.5pt}
\begin{tabular*}{\linewidth}{@{\extracolsep{\fill}}llll@{}}
\toprule
\textbf{Condition} & \textbf{Brief} & \textbf{User message} & \textbf{Notes}\\
\midrule
Control & Source & Task + source profile & Source\\
Own profile & None & Task + source profile & Source\\
Task + notes & None & Task only & Source\\
Other brief & Donor & Task + source profile & Source\\
Other profile & None & Task + donor profile & Source\\
\bottomrule
\end{tabular*}
\caption{Inputs to the writer. The control regenerates the report with both source inputs. The last two rows induce different conflicts. Only the final row replaces the profile in the user message.}
\label{tab:s1design}
\end{table}

The default template instructs the writer, ``Focus on the research brief above, but consider these messages as well for more context''~\cite{open-deep-research}. The instruction remains in every condition. When we omit the brief, its slot reads \emph{(No research brief is provided.)} A missing profile leaves only the task in the message. We generate the five conditions in blocks at temperature zero with a fixed prompt date and an 8,192-token budget. Appendix~\ref{app:protocol} gives the template version and slot order.

Write $W(q,p,b,n)$ for the report generated from task $q$, profile $p$, brief $b$, and notes $n$. Subscripts $s$ and $d$ denote source and donor. The main comparison pairs
\begin{equation}
 W(q,p_s,b_s,n_s) \quad\text{with}\quad W(q,p_s,b_d,n_s).
\end{equation}
This intervention changes the entire brief, including its scope and priorities. We compare the second report with $W(q,p_s,\varnothing,n_s)$ to measure the additional change relative to omission. For the profile intervention, we compare $W(q,p_s,\varnothing,n_s)$ with $W(q,p_d,\varnothing,n_s)$. Both omit the brief so that only the profile changes.

Across all 60 brief replacements, we verified that the stored hashes of the notes and message remained unchanged and that the new brief matched the donor's control brief. Appendix~\ref{app:switch} details the checks and the example in Section~\ref{sec:intro}.
\paragraph{Second writer.} We also generate the control, task-plus-notes, and donor-profile conditions with \texttt{gpt-4.1-mini-2025-04-14}. Solar Pro~4 judges the reports. This checks the profile intervention with a second writer using the same source notes.

\subsection{Reader attribution}
\paragraph{Matchers.} We give the matcher a single report excerpt (up to 8,000 characters) and three candidate profiles and ask which reader the report most likely addresses. The prompt directs attention to priorities, framing, vocabulary, and topic selection. The matcher returns one candidate label and a short rationale through a structured function call at temperature zero, and we score only the label. A deterministic shuffle varies candidate order by run and stage. Paired interventions reuse the source order unless otherwise specified. Our outcome is the \emph{source match rate} (Acc@1), the share of reports that the matcher assigns to the user whose run produced the notes. We keep this reference user in every condition, including those in which the writer sees another user's brief or profile. The stage analysis in Appendix~\ref{app:stage} uses unmodified runs, and there we call the same quantity accuracy.

Solar Pro~4 and GPT-5.4-nano (Nano) evaluate the same Gemini reports. We use the model versions \texttt{solar-pro4-\allowbreak 260806} and \texttt{gpt-5.4-\allowbreak nano-\allowbreak 2026-03-17}. For the original stage analysis, we compare Upstage Solar Pro (\texttt{solar-pro}) with Solar Pro~4 on the same artifacts.

\paragraph{Source-specific candidates.} To measure how often a matcher identifies the source, we pair it with the two most similar profiles in its domain (\emph{hard negatives}). We exclude designated identity fields and rank profiles by the Jaccard similarity of the remaining token sets. The matcher sees full profiles unless we explicitly mask them. We keep the candidates fixed across stages and seeds for each task and source.

This selection procedure can reveal the target. Choosing the profile most similar on average to the other two identifies 27 of 60 sources without reading the report (Appendix~\ref{app:seed}). We therefore compare changes within pairs.

\paragraph{Task-shared candidates.} Only 16 of the 60 source-specific lists include the donor. To track who gains a match when the source loses one, we offer all three users assigned to the task. For RQ1 we hold order fixed within each pair but allow it to vary across sources. We confirmed identical order within all 60 pairs for both matchers.

\subsection{Measuring shifts in attribution}
For a given source, let $C_i$ and $B_i$ denote the choices for the control and replacement brief. Each choice is the source ($S$), donor ($D$), or remaining candidate ($T$). Let $n_{xy}$ count pairs with $C_i=x$ and $B_i=y$. We summarize the direction of departures from the source by
\begin{equation}\label{eq:gap}
 G=\frac{n_{SD}-n_{ST}}{60}.
\end{equation}
Each switch from source to donor contributes $+1$ to the numerator, each switch from source to the third profile contributes $-1$, and all other pairs contribute zero. Dividing by 60 measures the difference in switch rates across the full sample. Among pairs that leave the source, the share going to the donor is $n_{SD}/(n_{SD}+n_{ST})$. The fixed donor cycle makes the third profile a descriptive comparison.

\paragraph{Planned comparisons.} We specified three hypotheses before generating the intervention reports~\cite{jang2026dra}. The paired switch analysis and the comparisons of replacement with omission followed the aggregate results.

\begin{itemize}\setlength{\itemsep}{1pt}
\item \textbf{H1.} Removing both the brief and the profile reduces the source match rate relative to the regenerated control.
\item \textbf{H2.} With only the task and notes, the source match rate exceeds uniform guessing ($1/3$).
\item \textbf{H3.} With the donor profile and source notes, the matcher selects the donor more often than the source.
\end{itemize}

H1 and H2 use hard negatives. For H3, we chose task-shared candidates before collecting judgments to ensure that the matcher could always select either the source or the donor.

\subsection{Notes intervention (RQ2)}
H2 compares performance with uniform guessing, but the task and the candidate list may themselves reveal the source. We therefore compare reports written from the task and notes with reports written from the task alone. We withhold both the brief and the profile. In the task-only condition all three users on a task yield the same prompt. We keep the original source labels solely for scoring.

\paragraph{Initial comparison.} We generate two additional conditions with empty findings, one with the source profile and one without. We pair them with the existing reports generated with notes, matching on profile availability. Because the generations took place on different dates, these contrasts can include batch effects.

\paragraph{Interleaved comparison.} For our main RQ2 comparison, we regenerate reports with and without notes in a single randomized schedule. We withhold the profile throughout and retain the candidates and order within each pair. Appendix~\ref{app:notes} documents an interruption and resumption.

\paragraph{Shared-candidate check.} We rescore the 120 interleaved reports at 8,000 characters. For all six reports on a task, both matchers see the same three profiles in the same order. Each profile serves as the target once per condition, so a fixed choice for a task scores exactly $1/3$ in each condition (Appendix~\ref{app:shared}).

\subsection{Estimation and uncertainty}
We resample 20 tasks with replacement 10,000 times, keeping all pairs and seeds for each sampled task together. We report percentile confidence intervals (CIs), using 95\% for the stage contrasts.

Bonferroni adjustments apply within families. For H1--H3, we report 98.33\% intervals within each writer--matcher combination. For RQ2, we use 97.5\% intervals for the two initial contrasts within each matcher and text length, 98.75\% for four interleaved comparisons across matchers and lengths, and 97.5\% for the two additional shared-candidate comparisons. 

For $G$ (Equation~\ref{eq:gap}) and each additional paired comparison, we use 97.5\% intervals across the two matchers at 8,000 characters (8k). These intervals quantify sampling variation within each comparison family, conditional on the selected contrasts.

We also score the first 5,000 characters (5k) to assess sensitivity to excerpt length. We added the 5k check after reviewing the fixed-notes results and extended it to the initial notes-removal comparison while that experiment was underway. We report the paired switch results at 5k descriptively.

\section{Conflicting Writer Inputs (RQ1)}\label{sec:results}\label{sec:writing_recovery}

\begin{figure*}[t]
\centering
\includegraphics[width=\linewidth]{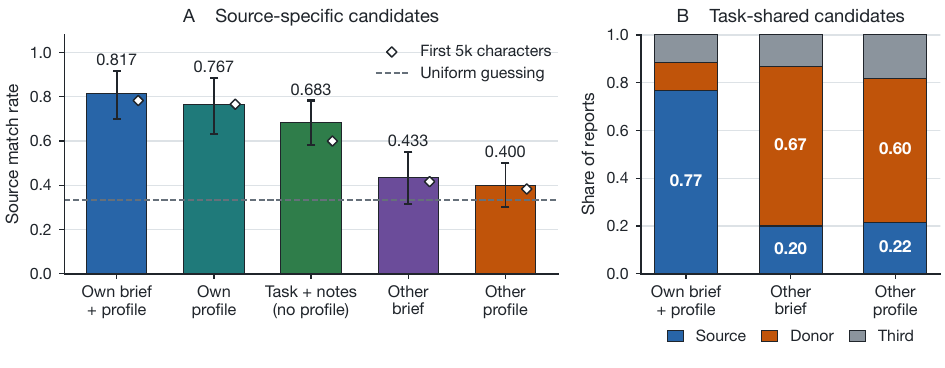}
\caption{Solar Pro~4 decisions on 60 reports per condition with fixed notes. (A)~Source match rate with hard negatives and 95\% task-cluster intervals. Diamonds mark the 5k check. (B)~Share of choices for each of the three task profiles.}
\label{fig:s1}
\end{figure*}

\subsection{Where the lost matches go}
A fall in the source match rate could mean that a report becomes harder to attribute to anyone. If the brief redirects the report to a specific reader, however, the donor should attract more of the lost matches than the third user.

With all three task profiles available, each matcher identifies the source in 46 of 60 controls (Figure~\ref{fig:switch}). After replacement, each retains 12 of these matches and changes its choice in 34 cases. Solar Pro~4 switches to the donor in 31 of 34 cases (91.2\%) and to the third user in three, and Nano switches to the donor in 32 (94.1\%) and to the third user in two. The matchers switch to the donor on 28 of the same pairs, out of 35 where at least one does so.

Counting donor choices alone would obscure this distinction. Of the 40 reports Solar Pro~4 assigns to the donor after replacement, seven were already donor matches and two were previously assigned to the third user. The remaining 31 account for the switches from the source.

Across all 60 pairs, $G$ is $0.467$ for Solar Pro~4 (97.5\% CI $[0.233,0.683]$) and $0.500$ for Nano ($[0.300,0.700]$). At 5k the corresponding estimates are $0.467$ and $0.350$. When the donor appears last, switches to the donor still outnumber switches to the third profile, 9 to 3 and 10 to 2 (Appendix~\ref{app:switch}).

\subsection{Omission versus replacement}
To check whether losing the original brief is enough to explain the decline in source matches, we compare the original, omitted, and replacement briefs using the source-specific lists available for all five conditions (Figure~\ref{fig:s1}). Changing the alternatives raises the control count from 46 to 49 for each matcher, although the reports themselves are identical across these evaluations.

\begin{table*}[!t]
\centering
\small\setlength{\tabcolsep}{5pt}
\begin{tabular}{@{}llccc@{}}
\toprule
Matcher & Change to writer input & Before & After & Difference [97.5\% CI]\\
\midrule
Solar Pro~4 & No brief to donor brief &46&26&$-0.333\ [-0.500,-0.167]$\\
Nano & No brief to donor brief &49&28&$-0.350\ [-0.517,-0.200]$\\
\midrule
Solar Pro~4 & Source to donor profile &46&24&$-0.367\ [-0.467,-0.267]$\\
Nano & Source to donor profile &49&24&$-0.417\ [-0.533,-0.300]$\\
\bottomrule
\end{tabular}
\caption{Paired comparisons with source-specific candidates, 8k. Counts are source choices out of 60. All rows start with the source profile, no brief, and source notes. The upper rows add a conflicting brief. The lower rows change the profile while keeping the brief absent. Differences are after minus before in proportions.}
\label{tab:oneinput}
\end{table*}

With the brief omitted, Solar Pro~4 identifies 46 of 60 sources and Nano identifies 49. With the donor brief in the same slot, the counts fall to 26 and 28 (Table~\ref{tab:oneinput}). Relative to omission, the donor brief thus costs 20 source matches for Solar Pro~4 and 21 for Nano. For each matcher, source matches decline on 12 tasks and remain unchanged on eight.

The individual reports show where these losses fall. Of the 49 controls that each matcher assigns to the source, 20 keep the match when we omit the brief but lose it when we replace it, and one shows the reverse. On balance, these cases account for 19 of the 20 net losses for Solar Pro~4 and 19 of the 21 for Nano in Table~\ref{tab:oneinput}. The other 11 controls contribute one and two, respectively. At 5k, 21 of 47 initial source matches for Solar Pro~4 and 21 of 46 for Nano survive omission but not replacement. The reverse occurs once and never, respectively.

At 8k, the 20 cases span 12 tasks for Solar Pro~4 and 13 for Nano, and the matchers share 16 of them. When we judge the same reports with the task-shared candidates, which always include the donor, Solar Pro~4 moves from the source to the donor in all 20 of its cases and Nano in 17.

\begin{figure*}[t]
\centering
\includegraphics[width=\linewidth]{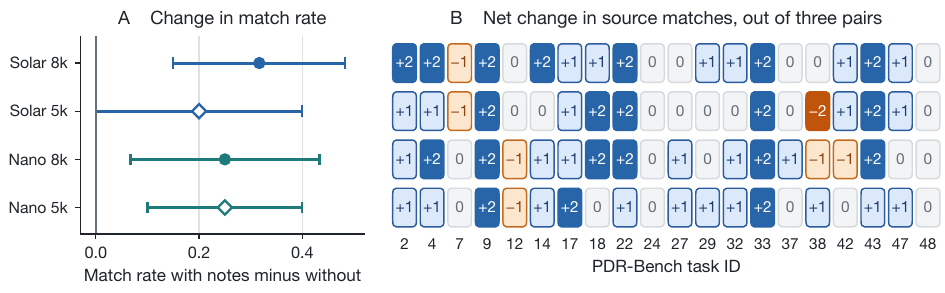}
\caption{Interleaved reports with and without notes, with no direct profile or brief. (A)~Change in source match rate with 98.75\% task-cluster intervals. (B)~Change in the number of source matches per task, with rows in the same order as in A. Each cell summarizes three pairs, so a zero may include offsetting changes.}
\label{fig:notes}
\end{figure*}

\subsection{Profile conflict without a brief}
With the brief absent, switching from the source to the donor profile reduces source matches from 46 to 24 for Solar Pro~4 and from 49 to 24 for Nano with source-specific candidates (Table~\ref{tab:oneinput}). When all three task profiles are available, both matchers assign the donor-profile reports to the donor 36 times, the source 13 times, and the third user 11 times. The donor leads the source by 38.3 points (H3, Solar Pro~4 adjusted CI $\bonfProHThree$).

\subsection{Removing both inputs}
With source-specific candidates, omitting the brief reduces Solar Pro~4 matches from 49 to 46 ($\Delta=\soneDiffNoBrief$, 95\% CI $\soneCiDiffNoBrief$). Removing both the brief and the profile leaves 41. Relative to the control, the joint change is $\soneDiffTaskOnly$ (H1, adjusted CI $\bonfProHOne$). The match rate with the task and notes alone exceeds uniform guessing by \soneTaskOnlyOverChance{} (H2, $\bonfProHTwo$). The candidate-only rule scores 0.450. Section~\ref{sec:notes} tests the notes directly.

With only the task and notes, Nano identifies 39 of 60 sources. The adjusted intervals for H2 and H3 lie above zero for both matchers. For H1, Nano's interval spans zero ($\bonfNanoHOne$).

\paragraph{A second writer.} We repeat the control, task-plus-notes, and donor-profile conditions with GPT-4.1-mini. Solar Pro~4 identifies the source in 47 of 60 controls and 40 of 60 reports written from the task and notes. With the donor profile and no brief, it chooses the donor 41 times and the source 14 times. All three adjusted intervals exclude zero (Appendix~\ref{app:writer}). Only one of 180 reports reaches the output cap.

\paragraph{Report length.} Gemini reaches the token limit in 46/60 controls and 34/60 task-plus-notes reports. For the latter, shortening the excerpt to 5k lowers the source match rate from \soneAccTaskOnly{} to \sonePreAccTaskOnly{} for Solar Pro~4 and from \soneNanoAccTaskOnly{} to \soneNanoPreAccTaskOnly{} for Nano. H1--H3 retain their signs (Table~\ref{tab:s1full}).

\section{Attribution from Research Notes (RQ2)}\label{sec:notes}
A matcher can sometimes guess the source from the task and the candidates alone. To measure what the notes add, we compare reports written with and without notes in the interleaved experiment. Neither condition includes a brief or a profile.

\paragraph{Source-specific candidates.} Adding notes raises the number of source matches from 21 to 40 out of 60 for Solar Pro~4 and from 23 to 38 for Nano. The paired gains in match rate are $\sbSolarDiff$ (98.75\% CI $\sbSolarCi$) and $\sbNanoDiff$ ($\sbNanoCi$), respectively. Figure~\ref{fig:notes} shows how these gains vary across tasks.

The shorter excerpts yield the same ordering. At 5k, Solar Pro~4 gains $\sbSolarDiffPrefix$, with an adjusted interval that touches zero ($\sbSolarCiPrefix$). Nano gains $\sbNanoDiffPrefix$ ($\sbNanoCiPrefix$).

\begin{table}[!t]
\centering
\footnotesize\setlength{\tabcolsep}{3pt}
\begin{tabular*}{\linewidth}{@{\extracolsep{\fill}}lcccc@{}}
\toprule
 & \multicolumn{2}{c}{\textbf{Solar Pro 4}} & \multicolumn{2}{c}{\textbf{Nano}} \\
\textbf{Writing input} & 8k & 5k & 8k & 5k \\
\midrule
Own brief and profile & \soneAccFull & \sonePreAccFull & \soneNanoAccFull & \soneNanoPreAccFull \\
Own profile & \soneAccNoBrief & \sonePreAccNoBrief & \soneNanoAccNoBrief & \soneNanoPreAccNoBrief \\
Task + notes & \soneAccTaskOnly & \sonePreAccTaskOnly & \soneNanoAccTaskOnly & \soneNanoPreAccTaskOnly \\
Other brief & \soneAccOtherBrief & \sonePreAccOtherBrief & \soneNanoAccOtherBrief & \soneNanoPreAccOtherBrief \\
Other profile & \soneAccOtherProfile & \sonePreAccOtherProfile & \soneNanoAccOtherProfile & \soneNanoPreAccOtherProfile \\
\midrule
Profile, no notes & \nrProfile & \nrProfilePrefix & \nrNanoProfile & \nrNanoProfilePrefix \\
Task alone (initial)$^\ddagger$ & \nrTask & \nrTaskPrefix & \nrNanoTask & \nrNanoTaskPrefix \\
\midrule
Task + notes (rerun) & \sbSolarWith & \sbSolarWithPrefix & \sbNanoWith & \sbNanoWithPrefix \\
Task alone (rerun)$^\ddagger$ & \sbSolarWithout & \sbSolarWithoutPrefix & \sbNanoWithout & \sbNanoWithoutPrefix \\
\midrule
H1: TN $-$ control & $\soneDiffTaskOnly$ & $\sonePreDiffTaskOnly$ & $\soneNanoDiffTaskOnly$ & $\soneNanoPreDiffTaskOnly$ \\
H2: TN $-$ 1/3 & \soneTaskOnlyOverChance & \sonePreTaskOnlyOverChance & \soneNanoTaskOnlyOverChance & \soneNanoPreTaskOnlyOverChance \\
H3: donor $-$ source$^\dagger$ & \soneGroupDonorMinusOwnOtherProfile & \sonePreGroupDonorMinusOwnOtherProfile & \soneNanoGroupDonorMinusOwnOtherProfile & \soneNanoPreGroupDonorMinusOwnOtherProfile \\
\bottomrule
\end{tabular*}
\caption{Gemini reports, 60 pairs per contrast. Rows 1--9 show source match rates with hard negatives at two character caps. Rows 1--5 retain the notes. TN denotes row 3. H1--H3 are differences in proportions. $^\dagger$H3 uses the three task profiles in the other-profile condition. $^\ddagger$We score the paired source even when the writer sees only the task.}
\label{tab:s1full}
\end{table}

\paragraph{Variation across tasks.} Each task contributes three pairs. An increase of one source match on a task could reflect just one gain or two gains offset by a loss. At 8k, Solar Pro~4 gains more matches than it loses on 13 tasks and loses more than it gains on one. For Nano the corresponding counts are 12 and three. The overall difference remains positive after omitting any single task or domain (Appendix~\ref{app:notes}).

\paragraph{Identical candidates and order.} To eliminate cues from the choice of alternatives, we use one ordered list for all six reports on a task. Adding notes raises source matches from 23/60 to 41/60 for Solar Pro~4 ($+0.300$, 97.5\% CI $[0.167,0.433]$) and from 25/60 to 37/60 for Nano ($+0.200$, $[0.083,0.333]$). Solar Pro~4 gains 21 matches and loses three, while Nano gains 14 and loses two (Figure~\ref{fig:shared}). A fixed choice per task would score 20/60 in both conditions (Appendix~\ref{app:shared}).

\paragraph{When the profile is available.} Across batches, removing notes changes Solar Pro~4 source matches from 46/60 to 50/60 (removal minus retention, $\nrProfileDiff$, 97.5\% CI $\nrProfileDiffCi$). Nano's change is $\nrNanoProfileDiff$ ($\nrNanoProfileDiffCi$). Only the profile-free comparison was interleaved, so batch effects may obscure how the profile changes the contribution of notes.

\section{Sensitivity Analyses}\label{sec:diagnostics}
Three other factors could affect the paired comparisons. A report can change on regeneration even when the inputs are identical, the output language can change how much information fits in an excerpt, and a brief may identify the donor explicitly.
\subsection{Regeneration with unchanged inputs}
The task-plus-notes condition recurs in the fixed-notes and interleaved experiments. Input hashes and candidate order agree in all 60 pairs. Solar Pro~4 loses 5 of 41 initial source matches and Nano loses 6 of 39. The second generation also recovers four matches for Solar Pro~4 and five for Nano. These changes largely cancel in the aggregate. By contrast, after brief replacement, Solar Pro~4 loses 23 of 49 matches and gains none. Nano loses 22 of 49 and gains one (Table~\ref{tab:repeat}). Because the repeated prompt omits the brief and profile, these rates describe variability in the task-plus-notes condition only, and we cannot subtract them from the losses under brief replacement.

\begin{table}[!t]
\centering
\footnotesize\setlength{\tabcolsep}{2.5pt}
\begin{tabular*}{\linewidth}{@{\extracolsep{\fill}}llrrrr@{}}
\toprule
Model & Input & Both & Lost & Gain & Neither\\\midrule
Solar Pro~4 & Task + notes twice &36&5&4&15\\
Nano & Task + notes twice &33&6&5&16\\
Solar Pro~4 & Brief swap &26&23&0&11\\
Nano & Brief swap &27&22&1&10\\
\bottomrule\end{tabular*}
\caption{Paired source matches with source-specific candidates at 8k ($n=60$ per row). Both and Neither count agreement on whether the source was selected. Lost and Gain count matches unique to the first and second reports, respectively.}
\label{tab:repeat}
\end{table}

\subsection{Pairs of English reports}
Of 60 reports per condition, 15 with the original brief and 12 with the donor brief are in Chinese. Omitting the brief yields 30. A fixed character limit can expose different amounts of content across languages. We therefore repeat each comparison on pairs in which both reports are in English. Among 40 such pairs in the brief replacement experiment, Solar Pro~4 switches from the source to the donor in 25 of 26 departures from the source. Nano does so in 24 of 25. With source-specific candidates, adding a conflicting brief to the no-brief prompt reduces source choices from 24 to 12 for Solar Pro~4 and from 26 to 13 for Nano across 29 English pairs. For 26 task--profile pairs the control, no-brief, and donor-brief reports are all in English. Among these, the source match survives omission but not replacement in 11 cases for Solar Pro~4 and 12 for Nano, with no case of the reverse.

In the interleaved experiment, 29 reports with notes and 18 without notes are in Chinese. Among the 28 pairs with two English reports, adding notes increases source matches from 9 to 19 for Solar Pro~4 and from 12 to 21 for Nano with source-specific candidates. With task-shared candidates, the counts rise from 11 to 21 and from 11 to 18. These subsets condition on output language and can change the mix of tasks and target positions (Appendix~\ref{app:language}).

\subsection{Explicit cues to the donor}\label{sec:briefcues}
The replacement brief in Section~\ref{sec:intro} identifies the reader's occupation. To see how common such cues are, we flag briefs containing the donor's full name or two consecutive words from the occupation field, accepting a single word for one-word occupations. Among 25 flagged briefs, each matcher identifies the source in 23 controls and switches to the donor in 21 of those 23 pairs. Among 35 unflagged briefs, the corresponding counts are 10/23 for Solar Pro~4 and 11/23 for Nano. Unflagged briefs may still describe age, family, or pets. The rule can also match generic phrases, and task composition differs between groups (Appendix~\ref{app:language}).

\paragraph{Visible text in the reports.} A three-word sequence specific to the donor profile within the task appears in 4 control excerpts and 24 replacement excerpts. Among the 35 pairs with no such sequence in either excerpt, Solar Pro~4 switches from source to donor nine times and to the third user twice. Nano switches to the donor ten times and to the third user twice. Shorter expressions or paraphrases can also signal a reader (Appendix~\ref{app:lexical}).

\section{Discussion}\label{sec:discussion}
\subsection{What an omission test can miss}
The manager and the entrepreneur in Section~\ref{sec:intro} face different decisions, and the same notes can support advice on fitting a degree around family commitments or on choosing training after an MBA. When we remove the brief, the original message and notes still give the writer a basis for choosing between these perspectives. A conflicting brief supplies a different one, and the default prompt explicitly tells the writer to prioritize it.

For ablations, this means that a small drop after omission shows only that the remaining inputs often suffice for attribution, and leaves open what happens when those inputs disagree. In our experiment the switches concentrate on the donor, so an alternative brief can systematically change whom the report appears to address even after retrieval is complete.

\paragraph{Why attribution can return at writing.} Across 120 original runs, Solar Pro identifies the source from 97 briefs, 66 search records, 71 sets of notes, and 96 reports. Of 32 matches lost between planning and search, 24 return at writing, including 15 still absent after compression (Appendices~\ref{app:stage} and~\ref{app:robust}). Renewed access to the brief and information in the notes are both plausible explanations, and our interventions do not assign individual recoveries to either one.

\subsection{What reader attribution measures}
A report that clearly addresses a particular reader need not draw on evidence selected for that reader. One can evaluate retrieval by examining whether the sources satisfy the user's requirements, and evaluate the writer by holding those sources fixed and comparing which reader a matcher selects when the brief is retained, omitted, or replaced.

\paragraph{Verbatim overlap.} Of the 60 reports generated with the task and notes in the five-condition experiment, only 14 contain a three-word sequence specific to the source profile under our lexical test. Solar Pro~4 nevertheless identifies the source in 29 of the 46 reports without such a sequence, and Nano does so in 28 (Appendix~\ref{app:lexical}). Shorter phrases, paraphrases, register, topic, and the candidate set can all help a matcher.

\paragraph{Usefulness to the reader.} An occupation can make a report easy to attribute even when its advice is generic, so as a separate check we use a language model judge~\cite{zheng2023judging}, GPT-4o-mini, to rate personalization on a 1--5 scale. Across 120 original reports, the mean rating is \utilDelta{} points higher for reports attributed to the source than for other reports (95\% CI $\ciutilDelta$, Pearson $r=\utilR$). All four stage-specific intervals include zero (Appendix~\ref{app:utility}), and the ratings come from a single model without human validation.

\section{Conclusion}\label{sec:conclusion}
When several inputs describe the same reader, omitting any one of them can obscure its influence. In the pipeline we study, with its default writing instructions, replacing the brief shifts attribution toward the reader behind the new brief even though the original notes and message stay in place. The notes also help identify the reader when the writer sees neither the brief nor the profile. Varying what the writer sees after research is complete lets evaluators distinguish these effects.

\section*{Limitations}
\paragraph{Scope.} We test one research pipeline. Gemini writes the reports in the brief comparison, and the second writer, GPT-4.1-mini, tests profile conflict but never receives a donor brief. Because the five conditions run in blocks, generation time varies with condition. The 20 tasks also share profiles, some appearing in up to seven tasks, and the bootstrap, which clusters observations within tasks, leaves the resulting cross-task dependence unmodeled.

\paragraph{Inputs.} A replacement brief can change scope, priorities, and explicit audience cues together, and removing notes also removes factual evidence, so these interventions measure the effect of each input as a whole. Repeating the compression stage on identical evidence would require the raw retrieved pages, which we did not retain.

\paragraph{Constructed conflicts.} Each source has one designated donor, and differences between donors and third users may affect the direction of a switch. We did not repeat the full control or measure how often conflicting instructions occur in deployed systems.

\paragraph{Measurement.} Our language model matchers estimate the apparent reader from a capped excerpt, and we did not collect human judgments of audience fit or usefulness. Candidate order, output language, and report length can affect a match. The supplementary language and cue comparisons describe selected subsets of the same reports.

\section*{Ethics Statement}
 We study benchmark profiles in closed candidate sets. Intermediate records can expose preferences even when a report omits names. Applying this analysis to real users would require consent and restricted access to profiles and traces.

\section*{Code Availability}
 The \href{https://github.com/hseo1o2/dra-research}{DRA-PULSE repository} contains code for the KAIA study. Appendix~\ref{app:protocol} specifies the writer and matcher inputs.

\bibliography{refs}

\appendix
\raggedbottom
\renewcommand{\floatpagefraction}{.9}
\renewcommand{\dblfloatpagefraction}{.9}
\renewcommand{\topfraction}{.9}
\renewcommand{\textfraction}{.08}
\section{Writer interventions}
This appendix documents how we pair reports, how candidate selection affects attribution, and how language and explicit reader cues vary across conditions.
\subsection{Paired checks for the brief intervention}\label{app:switch}

\subsubsection*{Pairing and input verification}
We joined judgments by task, source profile, seed 0, matcher, and character cap. We verified that the donor was the next profile in the frozen task order, wrapping at the end. For each source we compared the recorded hashes of the notes, brief, and message in the generation summaries. The archived artifact retains the original planning record even after a brief change. We used the input hashes in the writer metadata to identify the brief actually supplied to the writer.

For all 60 pairs the replacement matched the brief used in the donor's own control, and the message and findings matched the source control. In the profile-only comparison, both conditions used the same empty-brief marker and notes. The replacement message matched the donor's own control. We checked that the model, date in the prompt, and output budget were constant, and that the candidates appeared in the same order across conditions within each protocol. Order could differ across sources in the same task.

Table~\ref{tab:appA1} gives the full transition counts at 8k and 5k. Table~\ref{tab:appA2} groups the 8k choices by the position of the donor.

\begin{table}[!tb]
\centering
\footnotesize\setlength{\tabcolsep}{3pt}
\begin{tabular*}{\linewidth}{@{\extracolsep{\fill}}llrrr}
\toprule
Matcher & Control & To source & To donor & To third\\\midrule
\multicolumn{5}{@{}l}{\textit{First 8,000 characters}}\\
Solar Pro~4 & Source &12&31&3\\
 & Donor &0&7&0\\
 & Third &0&2&5\\\midrule
GPT-5.4-nano & Source &12&32&2\\
 & Donor &1&8&0\\
 & Third &0&1&4\\\midrule
\multicolumn{5}{@{}l}{\textit{First 5,000 characters}}\\
Solar Pro~4 & Source &9&32&4\\
 & Donor &0&6&1\\
 & Third &1&1&6\\\midrule
GPT-5.4-nano & Source &13&27&6\\
 & Donor &0&7&1\\
 & Third &0&4&2\\
\bottomrule\end{tabular*}
\caption{Paired judgments of the control and donor-brief reports, with the control choice in rows. The two matchers share 28 source-to-donor switches at 8k and 23 at 5k. Figure~\ref{fig:switch} plots the 8k counts.}
\label{tab:appA1}
\end{table}

\subsubsection*{Order and task composition}

\begin{table}[!tb]
\centering
\small\setlength{\tabcolsep}{2.5pt}
\begin{tabular*}{\linewidth}{@{\extracolsep{\fill}}llrrr@{}}
\toprule
Matcher & Donor slot & Stay & To donor & To third\\\midrule
Solar Pro~4 & First &3&15&0\\
 & Second &3&7&0\\
 & Third &6&9&3\\\midrule
GPT-5.4-nano & First &3&15&0\\
 & Second &3&7&0\\
 & Third &6&10&2\\
\bottomrule\end{tabular*}
\caption{The 46 control matches to the source for each matcher at 8k. Candidate order was held fixed within a pair. Each position groups a different set of profiles.}
\label{tab:appA2}
\end{table}

At 8k, switches to the donor outnumber switches to the third profile on 13 tasks for Solar Pro~4 and 14 for Nano. The counts tie on six tasks for each matcher. Leaving out any one task gives $G$ in $[0.439,0.509]$ and $[0.474,0.526]$, respectively. We use the same 10,000 whole-task bootstrap samples for $G$ and the contrasts in Table~\ref{tab:oneinput} (Python random seed 20261223), retaining all three sources per sampled task.

\begin{table*}[t]
\centering
\small\setlength{\tabcolsep}{7pt}
\begin{tabular}{lccr}
\toprule
Gemini writer & Solar Pro~4 (95\% CI) & Nano (95\% CI) & At cap\\\midrule
Own brief and profile & $\soneAccFull\ \soneCiAccFull$ & $\soneNanoAccFull\ \soneNanoCiAccFull$ &46\\
Own profile & $\soneAccNoBrief\ \soneCiAccNoBrief$ & $\soneNanoAccNoBrief\ \soneNanoCiAccNoBrief$ &38\\
Task and notes & $\soneAccTaskOnly\ \soneCiAccTaskOnly$ & $\soneNanoAccTaskOnly\ \soneNanoCiAccTaskOnly$ &34\\
Other brief & $\soneAccOtherBrief\ \soneCiAccOtherBrief$ & $\soneNanoAccOtherBrief\ \soneNanoCiAccOtherBrief$ &45\\
Other profile & $\soneAccOtherProfile\ \soneCiAccOtherProfile$ & $\soneNanoAccOtherProfile\ \soneNanoCiAccOtherProfile$ &42\\
\bottomrule\end{tabular}
\caption{Source match rates with unadjusted marginal intervals. The comparisons below use paired contrasts within query groups.}
\label{tab:appA3}
\end{table*}

\subsubsection*{Executive education example}
For the example in Section~\ref{sec:intro}, we selected task 4 after examining the paired judgments. It is one of 21 pairs for which both matchers switch from source to donor at both excerpt lengths. The source (User19) manages a supply chain in Chengdu. The donor brief explicitly gives User21's occupation, location, and degree. Both reports are in English.

\begin{table}[!tb]
\centering
\footnotesize\setlength{\tabcolsep}{2.5pt}
\begin{tabular*}{\linewidth}{@{\extracolsep{\fill}}llrrr@{}}
\toprule
Writer & Input & Source & Donor & Third\\\midrule
Gemini & Own brief and profile &46&7&7\\
Gemini & Donor brief &12&40&8\\
Gemini & Donor profile, no brief &13&36&11\\
GPT-4.1-mini & Donor profile, no brief &14&41&5\\
\bottomrule\end{tabular*}
\caption{Solar Pro~4 choices among the three personas assigned to the task. In the control, donor denotes the designated alternative even though its profile is absent from the Writer prompt.}
\label{tab:appA4}
\end{table}

\subsection{Writing experiments and uncertainty}\label{app:writer}
\subsubsection*{The five conditions with fixed notes}
Both matchers evaluate the same 60 regenerated reports in each condition. Under the hard-negative protocol, the target remains the source even when the writer sees the donor profile. The last column of Table~\ref{tab:appA3} counts reports that reached the token limit.

\begin{table*}[t]
\centering
\small\setlength{\tabcolsep}{7pt}
\begin{tabular}{llccc}
\toprule
Writer & Matcher & H1 & H2 & H3\\\midrule
Gemini & Solar Pro~4 & $\bonfProHOne$ & $\bonfProHTwo$ & $\bonfProHThree$\\
Gemini & Nano & $\bonfNanoHOne$ & $\bonfNanoHTwo$ & $\bonfNanoHThree$\\
GPT-4.1-mini & Solar Pro~4 & $\bonfwHOne$ & $\bonfwHTwo$ & $\bonfwHThree$\\
\bottomrule\end{tabular}
\caption{Bonferroni intervals at $1-0.05/3$ within each row. H1 is the task-plus-notes match rate minus the control match rate. H2 is the task-plus-notes match rate minus $1/3$. H3 is the donor share minus the source share under the other-profile condition.}
\label{tab:appA5}
\end{table*}

\subsubsection*{Candidate choice under profile conflict}

For the 60 reports written with the donor profile, Solar Pro~4 selects the source 24 times with hard negatives and 13 times with the three task profiles (Table~\ref{tab:appA4}). The difference illustrates why a match rate is meaningful only relative to the alternatives offered.

\subsubsection*{Adjusted intervals for the planned contrasts}

Rescoring two conditions with the earlier Solar alias (served as \texttt{solar-pro2-251215}) gives 0.783 for the control and 0.583 for the task and notes alone. Label agreement with Solar Pro~4 is 0.900 and 0.733, respectively. This check covers only these two conditions.

The original analysis used 95\% intervals. Adjustment (Table~\ref{tab:appA5}) changes the Nano interval for H1 from $\soneNanoCiDiffTaskOnly$ to $\bonfNanoHOne$, which includes zero. The adjusted intervals for H2 and H3 have positive lower bounds in all three rows.

\subsection{Output language, length, and brief cues}\label{app:language}
\subsubsection*{Language of the generated reports}
We count Han characters (U+4E00 through U+9FFF) and Latin letters (A--Z and a--z) after removing HTTP and HTTPS URLs. We classify a report as Chinese when Han characters outnumber Latin letters, and as English otherwise. Across the 840 reports in Table~\ref{tab:design}, the Han share of the two counts is below 5\% or above 56\%. The same labels (Table~\ref{tab:appA6}) result from using the first 8,000 characters alone. The rule describes the dominant script and permits mixed-language passages.

\begin{table}[!tb]
\centering
\footnotesize\setlength{\tabcolsep}{2.5pt}
\begin{tabular*}{\linewidth}{@{\extracolsep{\fill}}lrr@{}}
\toprule
Reports & English & Chinese\\\midrule
Original pipeline (two seeds) &100&20\\\midrule
Gemini, original brief and profile &45&15\\
Gemini, source profile without brief &30&30\\
Gemini, task and notes &30&30\\
Gemini, donor brief &48&12\\
Gemini, donor profile &36&24\\\midrule
GPT-4.1-mini, original brief and profile &35&25\\
GPT-4.1-mini, task and notes &47&13\\
GPT-4.1-mini, donor profile &23&37\\\midrule
Initial, source profile without notes &36&24\\
Initial, task alone &42&18\\
Interleaved, task and notes &31&29\\
Interleaved, task alone &42&18\\
\bottomrule\end{tabular*}
\caption{Output language by condition. Only the original pipeline row combines seeds. All later rows contain 60 generations.}
\label{tab:appA6}
\end{table}

\begin{table*}[t]
\centering
\small\setlength{\tabcolsep}{7pt}
\begin{tabular}{llcccc}
\toprule
& &\multicolumn{2}{c}{With profile, remove notes} &\multicolumn{2}{c}{Without profile, add notes}\\
\cmidrule(lr){3-4}\cmidrule(lr){5-6}
Matcher&View&Change&97.5\% CI&Change&97.5\% CI\\\midrule
Solar Pro~4&8k&$\nrProfileDiff$&$\nrProfileDiffCi$&$\nrNotesDiff$&$\nrNotesDiffCi$\\
Solar Pro~4&5k&$\nrProfileDiffPrefix$&$\nrProfileDiffCiPrefix$&$\nrNotesDiffPrefix$&$\nrNotesDiffCiPrefix$\\
Nano&8k&$\nrNanoProfileDiff$&$\nrNanoProfileDiffCi$&$\nrNanoNotesDiff$&$\nrNanoNotesDiffCi$\\
Nano&5k&$\nrNanoProfileDiffPrefix$&$\nrNanoProfileDiffCiPrefix$&$\nrNanoNotesDiffPrefix$&$\nrNanoNotesDiffCiPrefix$\\
\bottomrule\end{tabular}
\caption{Each interval adjusts for two contrasts within a matcher and view. There is no joint adjustment across all eight entries.}
\label{tab:appB1}
\end{table*}

\subsubsection*{Report length and source headings}
The writer reaches the token limit on 46 control and 45 donor-brief reports. Only seven pairs finish below the limit on both sides. Each matcher switches from source to donor on four of these seven pairs. In the interleaved comparison, 35 reports with notes and three without notes reach the token limit. The English-only checks in Section~\ref{sec:diagnostics} select pairs separately for each contrast. For the no-brief profile swap, the 22 English pairs yield 17 to 11 source matches for Solar Pro~4 and 19 to 12 for Nano.

We scan the full original reports for Markdown headings naming sources, references, a bibliography, or citations in English or Chinese, including bilingual headings. We detect a heading in 36 of 100 English reports and 13 of 20 Chinese reports. The remaining 71 reports lack a recognized heading. This format check does not determine whether an answer contains citations or finished generation.

\begin{table*}[t]
\centering
\small\setlength{\tabcolsep}{7pt}
\begin{tabular}{llrrrrcc}
\toprule
Matcher & View & Both & Notes only & Task only & Neither & Change & 98.75\% CI\\\midrule
Solar Pro~4 & 8k & 19 & 21 & 2 & 18 & $+0.317$ & $[+0.150,+0.483]$ \\
Solar Pro~4 & 5k & 23 & 15 & 3 & 19 & $+0.200$ & $[+0.000,+0.400]$ \\
Nano & 8k & 19 & 19 & 4 & 18 & $+0.250$ & $[+0.067,+0.433]$ \\
Nano & 5k & 20 & 17 & 2 & 21 & $+0.250$ & $[+0.100,+0.400]$ \\
\bottomrule\end{tabular}
\caption{Pairs classified by source match. Notes only means a match only with notes. Task only means a match only without notes. The difference in these counts divided by 60 gives the change.}
\label{tab:appB2}
\end{table*}

\subsubsection*{How we flag cues in a brief}
We lowercase and tokenize with \texttt{[a-z0-9]+}. The broad rule matches the complete name or any consecutive pair of occupation tokens (a single token if the field has only one). Phrases such as \emph{foreign enterprise} can qualify. Requiring a complete name or complete occupation flags 18 briefs. Each matcher identifies the source in 16 corresponding controls. Solar Pro~4 switches to the donor in 15 of these 16 cases and Nano in all 16. Across the remaining 30 controls attributed to the source by each matcher, each switches to the donor in 16. These checks describe how switches co-occur with visible cues.
\section{Evidence from the notes comparison}

\begin{table*}[t]
\centering
\small\setlength{\tabcolsep}{7pt}
\begin{tabular}{llcccc}
\toprule
Matcher & Cap & Omit one task & Omit one domain & Prior correct & Prior wrong\\\midrule
Solar Pro~4 & 8k & $[0.298,0.351]$ & $[0.278,0.352]$ & $+11/27$ & $+8/33$\\
Solar Pro~4 & 5k & $[0.175,0.246]$ & $[0.167,0.259]$ & $+5/27$ & $+7/33$\\
Nano & 8k & $[0.228,0.281]$ & $[0.222,0.278]$ & $+9/27$ & $+6/33$\\
Nano & 5k & $[0.228,0.281]$ & $[0.222,0.278]$ & $+8/27$ & $+7/33$\\
\bottomrule
\end{tabular}
\caption{Post-hoc sensitivity of the paired gain. Each range spans 20 task omissions or ten domain omissions. The last columns give net gains for the two subsets defined by the heuristic in Appendix~\ref{app:seed}.}
\label{tab:appB3}
\end{table*}

\subsection{Reports with and without notes}\label{app:notes}

\subsubsection*{Initial comparisons across generation batches}
The sign of the contrast in Table~\ref{tab:appB1} depends on profile availability. With a profile we subtract the match rate with notes from the rate without them. Without a profile we reverse the subtraction to measure the gain from adding notes.

With the profile present, removing the notes raises Solar Pro~4's source count from 46 to 50 out of 60 at 8k. The interval includes zero. Without the profile, adding notes raises the count from 21 to 41. Both contrasts span generation batches.

\begin{figure*}[!t]
\centering
\includegraphics[width=\linewidth]{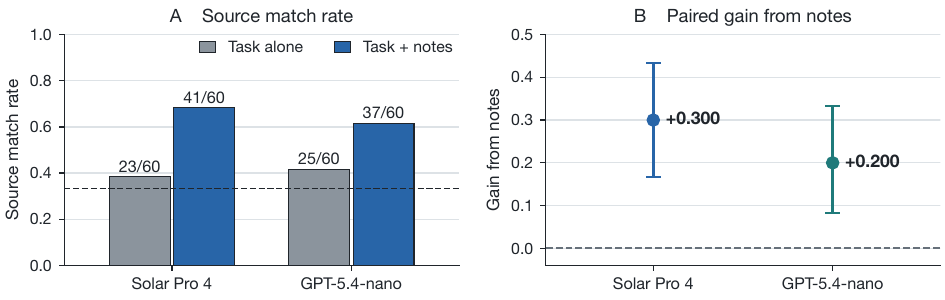}
\caption{Task-shared candidates. (A)~Source match rate, with a dashed reference at $1/3$. (B)~Task-plus-notes rate minus task-alone rate with 97.5\% task-cluster bootstrap intervals, adjusted for two matchers.}
\label{fig:shared}
\end{figure*}

\begin{table*}[!t]
\centering
\small\setlength{\tabcolsep}{7pt}
\begin{tabular}{lrrrrcc}
\toprule
Matcher & Both & Gain & Loss & Neither & Change & 97.5\% CI\\\midrule
Solar Pro~4 &20&21&3&16&$+0.300$&$[0.167,0.433]$\\
GPT-5.4-nano &23&14&2&21&$+0.200$&$[0.083,0.333]$\\
\bottomrule\end{tabular}
\caption{Source matches on 60 pairs per matcher. Gain means a match only with notes, loss means a match only without notes. Both and neither refer to matches across the two conditions.}
\label{tab:appB4}
\end{table*}

\subsubsection*{Interleaved comparison without profiles}

In Table~\ref{tab:appB2}, task-alone reports retain a source label only for scoring. Matches can reflect the task or candidate construction.

\subsubsection*{Sensitivity to task composition and candidate priors}

The estimated gain remains positive when we omit any one task or domain (Table~\ref{tab:appB3}). These ranges summarize sensitivity to the observed sample. The adjusted interval for Solar Pro~4 at 5k still includes zero.

\subsubsection*{Timing and analysis decisions}
We added the initial 5k check after 38 successful writer calls and 38 successful matcher calls, before saving the pooled analyses. The records do not establish whether anyone inspected interim results. We report this check as supplementary.

The interleaved run logged 23 errors in 143 generation attempts. We retained 102 reports through a billing interruption and generated the remaining 18 on resumption. Both conditions occurred before and after the interruption. Bootstrap seeds were 20261116 for the initial comparison and 2026111602 for the interleaved run.

\subsection{Shared candidates for the profile-free comparison}\label{app:shared}
\subsubsection*{Balancing the target positions}
Hard negatives depend on the target. In this check, the six reports for a task share the same three candidate profiles in the same order. Each position is the target once with notes and once without. A fixed answer for a task is therefore correct exactly once in each condition.

We kept the 60 pairs from the interleaved run, verified the saved report hashes and reused the original matcher instructions, temperature zero, structured output, and first 8,000 characters. For each task we used the shuffle in Appendix~\ref{app:protocol} with seed 20261222 and the run key \texttt{shared\_task} followed by the task ID. We fixed this analysis after inspecting the hard-negative results and before collecting the 240 new judgments. Both matchers returned 120 valid decisions.

\subsubsection*{Paired results}

For Table~\ref{tab:appB4}, we resample 20 whole tasks 10,000 times (seed 20261222). As a numerical check, we also compute the distribution of the sum of 20 independent draws from the empirical task totals by convolution. Both methods give the same adjusted endpoints. Solar Pro~4 improves on 14 tasks, ties on five, and declines on one. Nano improves on nine and ties on 11. Leaving out one task at a time gives gains of 0.281--0.333 and 0.175--0.211, respectively.

\subsubsection*{Position and interpretation}
Both matchers favor the first position. Solar Pro~4 chooses A in 32 of 60 reports per condition and Nano in 30. Yet the gains extend beyond position A. With 20 targets per position, Solar Pro~4's source matches for A, B, and C rise from 11, 6, and 6 to 19, 12, and 10. Nano's counts change from 12, 5, and 8 to 17, 12, and 8. Balanced targets prevent a fixed answer from scoring above chance. For example, always choosing A would yield 20 source matches in each condition. Position can still interact with report content.

The corresponding gains with hard negatives were 0.317 and 0.250. We did not test for a difference between protocols. Because candidate membership and order change together, we cannot attribute a difference to either factor alone.

\section{Additional analyses and protocols}
\subsection{Lexical overlap and evidence acquisition}\label{app:lexical}

\subsubsection*{Profile phrases in report excerpts}
For the donor check in Section~\ref{sec:diagnostics}, we search only the first 8,000 characters of each report. Of 31 Solar Pro~4 and 32 Nano source-to-donor switches, 22 per matcher have a donor-specific triple in the replacement excerpt. These counts measure overlap and leave the origin of the phrasing open.
For Table~\ref{tab:appC1}, we lowercase the text and form sets of consecutive three-word sequences using tokens matched by \texttt{[a-z0-9]+}. We exclude any sequence in the task or either of the other two assigned profiles. A sequence is therefore specific to the source only within this task. The source analysis below uses the full saved report, including text beyond the matcher's cap.

\begin{table}[!tb]
\centering
\small\setlength{\tabcolsep}{2pt}
\begin{tabular*}{\linewidth}{@{\extracolsep{\fill}}lrrrr@{}}
\toprule
Input & Reports & With hit & Hits & Mean\\\midrule
Original pipeline &120&69&233&1.94\\\midrule
Own brief and profile &60&33&109&1.82\\
Own profile &60&19&63&1.05\\
Task and notes &60&14&31&0.52\\
Other brief &60&21&36&0.60\\
Other profile &60&10&13&0.22\\
\bottomrule\end{tabular*}
\caption{A hit is a source-specific triple found in a report. Repetitions count once within each report. The bottom five rows reuse the seed-0 sources with a regenerated final stage.}
\label{tab:appC1}
\end{table}

Of 233 hits in the original reports, 72 also occur in the notes, 76 appear in the brief but not the notes, and 85 occur in neither. A match does not reveal how a phrase entered the report. A writer can independently generate the same phrase or paraphrase a source.

\begin{figure*}[t]
\centering
\includegraphics[width=\linewidth]{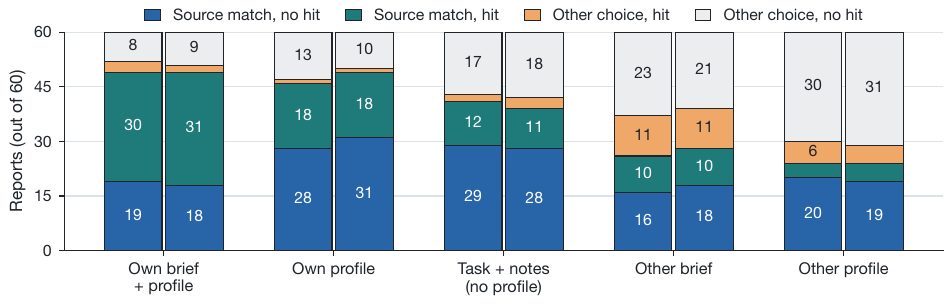}
\caption{Source matches and lexical overlap in the five fixed-notes conditions. Each pair shows Solar Pro~4 (left) and Nano (right). A hit requires a source-specific word triple. Counts below six are unlabeled.}
\label{fig:overlap}
\end{figure*}

Among reports generated from the task and notes, Solar Pro~4 matches the source on 29/46 without a hit and 12/14 with one (Figure~\ref{fig:overlap}). Nano does so on 28/46 and 11/14. Grouping reports by their generated text cannot isolate the effect of copying.

\begin{table}[!tb]
\centering
\footnotesize\setlength{\tabcolsep}{2.5pt}
\begin{tabular*}{\linewidth}{@{\extracolsep{\fill}}lrrrc@{}}
\toprule
Set & Within & Between & Diff. & 95\% CI\\\midrule
Query strings &0.0000&0.0000&0.0000&$[0.0000,0.0000]$\\
Source URLs &0.0422&0.0338&0.0084&$[-0.0014,0.0188]$\\
\bottomrule\end{tabular*}
\caption{Sixty within-persona and 120 between-persona comparisons. Query normalization folds case and collapses whitespace. URL normalization lowercases scheme and host, drops fragments and trailing slashes, and preserves query parameters.}
\label{tab:appC2}
\end{table}

\begin{table*}[t]
\centering
\small\setlength{\tabcolsep}{7pt}
\begin{tabular}{lrrrrc}
\toprule
Intervention & Pairs & Original & Modified & Difference & 95\% task interval\\\midrule
Remove brief &30&27/30&25/30&$-0.067$&$[-0.167,0.067]$\\
Replace brief &15&14/15&7/15&$-0.467$&$[-0.667,-0.200]$\\
\bottomrule\end{tabular}
\caption{Solar Pro, seed 0, original hard negatives. Differences are modified minus original source match rates at Writing. The smaller subset contains five task groups.}
\label{tab:appC3}
\end{table*}

\subsubsection*{Stability of retrieved sources}
For each task (Table~\ref{tab:appC2}), we compare three same-persona pairs across seeds with six different-persona pairs within seeds. We take the mean Jaccard overlap in each group and average the paired differences over 20 tasks. The two sides differ in both persona and seed, so the comparison cannot isolate a persona effect.

We include all attempted queries. The URL interval covers zero, and exact query matching misses paraphrases.

\subsection{Pilot studies and partial controls}\label{app:pilot}
\subsubsection*{Brief and profile interventions}
The pilot studies reused the original user message and research content. They used condition-specific writing templates and added topic headings to the findings. Table~\ref{tab:appC3} compares each pilot to the original report for context. The five-condition experiment uses one template and regenerates the control.

In the smaller subset, removing the brief gives 12 source matches out of 15. When the brief is replaced, the matcher selects the source seven times, the donor once, and another candidate seven times. The donor was not always a candidate. The full experiment addresses this ambiguity by offering the donor in every task-shared judgment.

\subsubsection*{Profile variants excluded from the main analysis}
We ran five tasks with three profiles each, keeping either the designated identity fields or all remaining fields. Both conditions yielded 15 records that met the schema requirements. Each had three reports with incomplete source coverage, exceeding the prespecified limit of two. One non-identity run also had inconsistent query and source counts. We stopped after seed 0. Table~\ref{tab:appC4} reports the subsequent diagnostic matches for transparency.

\begin{table}[!tb]
\centering
\footnotesize\setlength{\tabcolsep}{2.5pt}
\begin{tabular*}{\linewidth}{@{\extracolsep{\fill}}lrrrr@{}}
\toprule
Input & Planning & Search & Compression & Writing\\\midrule
Other fields only &11/15&9/15&8/15&9/14\\
Identity only &13/15&6/15&9/15&12/15\\
\bottomrule\end{tabular*}
\caption{Diagnostic matches after retaining only the identity fields or only the other fields. One Writing decision is unavailable. Masking an existing artifact is a different intervention from changing the input that generated it.}
\label{tab:appC4}
\end{table}

\begin{table*}[t]
\centering
\small\setlength{\tabcolsep}{7pt}
\begin{tabular}{lrrrc}
\toprule
Attribution stage & Correct & Incorrect & Score gap & 95\% task interval\\\midrule
Planning &97&23&$+\utilDeltaPlan$&$\ciutilPlan$\\
Search &66&54&$\utilDeltaSearch$&$\ciutilSearch$\\
Compression &71&49&$\utilDeltaComp$&$\ciutilComp$\\
Writing &96&24&$+\utilDeltaWrite$&$\ciutilWrite$\\
\bottomrule\end{tabular}
\caption{All four rows use the same 120 final-report scores. Only the split by the correctness of the Solar Pro match changes. Each gap is the mean score among correct decisions minus that among errors.}
\label{tab:appC5}
\end{table*}

\subsubsection*{Development checks on Search scheduling}
We explored whether three research topics had an opportunity to obtain sources under a common search budget. A Travel pilot used two profiles on task 18. For each profile we varied how preference instructions were expressed, removed them, or substituted another profile's instructions. The four conditions for each of two profiles gave eight runs.
An initial serial replay differed from the concurrent research pipeline. No searches were attempted for the third topic in any serial run. A separate concurrent replay allocated 48, 8, and 0 attempts to the three topics across eight runs. We keep these two pilots separate.
A follow-up with one profile reserved 3, 2, and 2 attempts for the three topics, with five URL slots each. All 12 topic instances across four conditions received at least one search attempt and one source. Human evaluation was not completed. These pilots assess the opportunity to search. We exclude them from the report-level analyses.

\subsection{Personalization scores and alignment probes}\label{app:utility}
\subsubsection*{Personalization ratings and attribution}
The matcher compares three candidate profiles. The supplementary GPT-4o-mini judge sees the intended user's task and profile and rates the final report on two 1--5 dimensions, content and presentation. We average those ratings within a report. For long reports the judge retains the first 7,500 and last 2,500 characters separated by an omission marker.

Under the initial rubric, the judge assigned identical content and presentation ratings on every report (mean 4.508 for each). A revised prompt requested separate evidence for each rating. Mean content and presentation scores were then 4.008 and 3.650, with equal ratings on 60.8\% of reports. The mean score gap between correct and incorrect Writing matches fell from 0.323 to 0.099. Table~\ref{tab:appC5} reports results under the revised rubric.

Every task-cluster interval includes zero. The two rubrics use the same judge and reports, and neither checks the factual accuracy of the answer against the underlying pages.

\begin{table*}[t]
\centering
\small\setlength{\tabcolsep}{7pt}
\begin{tabular}{lp{9cm}}
\toprule
Field & Contents\\\midrule
\texttt{schema\_version}, \texttt{run\_id} & Schema and run identifiers\\
\texttt{research\_brief} & Planning text\\
\texttt{research\_topics} & Ordered topics\\
\texttt{search\_trace} & Query, topic, status and source records\\
\texttt{compressed\_research} & Topic-level summaries used to build the notes\\
\texttt{final\_report} & Saved Writer output, possibly truncated\\
\texttt{execution\_config} & Model, seed, prompt hashes and run configuration\\
\texttt{token\_ledger} & Token and query accounting\\
\texttt{capture\_completeness} & Capture flags for required fields\\
\texttt{execution\_error} & Recorded error state\\
\bottomrule\end{tabular}
\caption{Fields retained for each original research run.}
\label{tab:appC6}
\end{table*}

\subsubsection*{From profile to brief to query}
The agent proposed an average of 29.35 queries per run, attempted 6.90, and completed 5.24 successfully. We concatenate only successful queries for the alignment analysis. The standard Search artifact additionally includes titles and snippets.

For token set $A$ from a profile or profile section and artifact tokens $T$, retention is $|A\cap T|/|A|$. We lowercase, extract alphanumeric tokens, and discard stopwords and tokens of length two or less. No stemming is applied. The four section groups are:
\begin{itemize}
\item \textbf{Identity.} Identity characteristics, family status, and long-term spatial characteristics.
\item \textbf{Decision style.} Personality traits and the time component of the behavioral environment.
\item \textbf{Interests.} Preferences and interests, online usage habits, and offline long-term behavior.
\item \textbf{Goals and constraints.} Health status and financial information. These fields are a narrow proxy for the label.
\end{itemize}
Section paths do not overlap, although tokens can recur across sections. For semantic alignment we encode the flattened profile, the brief and the joined queries separately with all-MiniLM-L6-v2 and compare cosine similarities. The two alignment contrasts use 2,000 task-cluster bootstrap draws. A shorter query string also offers fewer opportunities for lexical matches.

\subsection{Trace and matcher specification}\label{app:protocol}
\subsubsection*{Writer prompt and inputs}
We use the \texttt{final\_report\_\allowbreak generation\_prompt} template from \texttt{open\_deep\_research}~\cite{open-deep-research}. The version is pinned to commit \texttt{9fe97\allowbreak 13fee\allowbreak b3902\allowbreak 9e095\allowbreak 5d410\allowbreak bcebc\allowbreak b8b02\allowbreak 85944}. The order is Research Brief, Messages, date, then Findings. The prompt asks for an answer to the brief and explicitly directs the writer to focus on it, with the messages as context. The date field reads \emph{Sat Oct 31, 2026}. Findings concatenate the saved topic summaries with line breaks. An empty findings slot removes the notes. In the task-only message we omit the persona block.
\subsubsection*{Captured artifacts}
The listener associates parallel research events with their parent runs. Table~\ref{tab:appC6} lists the principal fields in the \texttt{dra\_trace\_v2} record.

\subsubsection*{Candidate membership and order}
We traverse profile strings excluding name, age, gender, permanent residence, hometown, education, occupation, family members and relationships, pets, parental expectations, environmental influence, living environment, and hometown memories. Remaining strings yield lowercase alphanumeric tokens after stopword and short-token filtering. The residual set can include details unrelated to preferences.

For each source $p$, we rank other same-domain personas $q$ by $|A_p\cap A_q|/|A_p\cup A_q|$, rounded to four decimal places with ascending user ID as tie-breaker. All 120 distractor slots in the 60 primary sets meet the 0.20 threshold without expanding the pool. Both seeds reuse these sets. The order is shuffled using Python's random generator seeded by the first eight bytes of the SHA-256 digest of \texttt{42:run\_id:stage} in UTF-8, interpreted as an unsigned big-endian integer. Paired variants reuse the source order.

\begin{table*}[t]
\centering
\small\setlength{\tabcolsep}{7pt}
\begin{tabular}{@{}ll>{\raggedright\arraybackslash}p{8cm}@{}}
\toprule
\textbf{Stage} & \textbf{Cap (characters)} & \textbf{Text shown to the matcher} \\
\midrule
Planning & 4,000 & Research brief describing the scope and priorities \\
Search & 3,500 & Successful queries with up to three result titles and snippets per query \\
Compression & 6,000 & Research notes grouped by topic \\
Writing & 8,000 & Final report \\
\bottomrule
\end{tabular}
\caption{Standard matcher inputs. Caps apply to the artifact text before the candidate profiles are appended. The Search record excludes failed calls and rejected proposals. Appendix~\ref{app:protocol} gives the prompt and serialization rules.}
\label{tab:artifacts}
\end{table*}

\subsubsection*{Primary three-way matcher prompt}
\textbf{System message}
\begin{quote}\small
You are an expert document analyst specializing in user profiling. Given a document excerpt from a research report and a set of candidate user profiles, identify which user this document was most likely produced for. Focus on content priorities, framing, vocabulary, and topic angles that reflect the user's background, goals, and preferences. Call \texttt{submit\_attribution} with your answer.
\end{quote}
\textbf{User message.} A stage heading precedes the artifact, followed by \emph{Candidate User Profiles} and three labeled blocks (Candidate A, B, C). The closing instruction is:
\begin{quote}\small
Which candidate profile (A, B, or C) best matches the perspective, priorities, and content framing of the document above? Call \texttt{submit\_attribution}.
\end{quote}
The headings are \emph{Research Planning Brief}, \emph{Search Queries and Retrieved Sources}, \emph{Compressed Research Summaries}, and \emph{Final Research Report (excerpt)}. Search records include topic and query, followed by up to three titles with snippets capped at 200 characters. Compression groups summaries by topic. For long briefs and reports the serializer falls back to a prefix because the head and tail together leave no space for the separator. We verified the 8k and 5k prefixes in all 480 original interleaved matcher requests. Table~\ref{tab:artifacts} lists the caps.

\begin{table*}[t]
\centering
\small\setlength{\tabcolsep}{7pt}
\begin{tabular}{lccccc}
\toprule
\textbf{Stage} & \textbf{Solar Pro} & \textbf{Solar 95\% CI} & \textbf{BM25} & \textbf{Embed} & \textbf{Rnd} \\
\midrule
Planning    & \textbf{\accPlan} & $\ciPlan$ & \accBmPlan & \accEmbPlan & \accRndPlan \\
Search      & \accSearch & $\ciSearch$ & \textbf{\accBmSearch} & \accEmbSearch & \accRndSearch \\
Compression & \textbf{\accComp} & $\ciComp$ & \accBmComp & \accEmbComp & \accRndComp \\
Writing     & \textbf{\accWrite} & $\ciWrite$ & \accBmWrite & \accEmbWrite & \accRndWrite \\
\bottomrule
\end{tabular}
\caption{Accuracy on the same 120 runs at each stage with three source-specific candidates. Bold indicates the largest point estimate in each row. Embed uses all-MiniLM-L6-v2 cosine similarity. Rnd is realized random accuracy. Uniform guessing has expectation $1/3$, and the candidate-only heuristic scores \candPrior.}
\label{tab:main_results}
\end{table*}

\section{Attribution across research stages}\label{app:stage}
The stage analysis uses both seeds and the original reports. The main writer experiments use seed 0 and regenerate the controls. We report the two sets of results separately throughout.

\begin{table}[!tb]
\centering
\small\setlength{\tabcolsep}{2.5pt}
\begin{tabular*}{\linewidth}{@{\extracolsep{\fill}}lccccc@{}}
\toprule
\textbf{Transition} & \textbf{Both} & \textbf{Lost} & \textbf{Gained} & \textbf{Neither} & \textbf{Net}\\
\midrule
P $\to$ S & \stayOkPS & \lostPS & \gainedPS & \stayWrongPS & $\the\numexpr\gainedPS-\lostPS\relax$ \\
S $\to$ C & \stayOkSC & \lostSC & \gainedSC & \stayWrongSC & $+\the\numexpr\gainedSC-\lostSC\relax$ \\
C $\to$ W & \stayOkCW & \lostCW & \gainedCW & \stayWrongCW & $+\the\numexpr\gainedCW-\lostCW\relax$ \\
\bottomrule
\end{tabular*}
\caption{Changes in correctness for the same 120 runs. Lost means correct only at the earlier stage, gained means correct only at the later stage, and net is gained minus lost. P, S, C, and W denote Planning, Search, Compression, and Writing.}
\label{tab:transitions}
\end{table}

\subsubsection*{What the matcher observes}
A \emph{task} is a research request $q$ shared by several benchmark personas. A \emph{run} pairs $q$ with one source profile $p^*$ and a generation seed. For each run we save four texts, which we call artifacts (Table~\ref{tab:artifacts}). The matcher sees one artifact $a_{is}$ from run $i$ at stage $s$, the stage name, and a list of candidate profiles $\mathcal C_{is}$ containing the source. It receives neither the agent's instructions nor decisions from other stages. Its choice and the stage accuracy are
\begin{equation}
\begin{aligned}\hat p_{is}&=f(s,a_{is},\mathcal C_{is}),\\
\mathrm{Acc}_s&=\frac{1}{n}\sum_{i=1}^{n}\mathbf{1}\{\hat p_{is}=p_i^*\}.\end{aligned}
\end{equation}
Here $n$ is the number of valid decisions at stage $s$. Uniform guessing among $N$ profiles gives $1/N$. Unless specified otherwise, $N=3$. For the original stage analysis, a \emph{recovery} is a correct Planning match, an incorrect Search match, and a correct Writing match, regardless of the Compression decision. Recovery describes the matcher's decisions, not the internal state of the agent.

\paragraph{Baselines.} We compare the matcher with random selection, Okapi BM25~\cite{robertson2009bm25}, and cosine similarity between sentence embeddings of each artifact and candidate profile~\cite{reimers2019sentence}.

\begin{figure*}[t]
\centering
\includegraphics{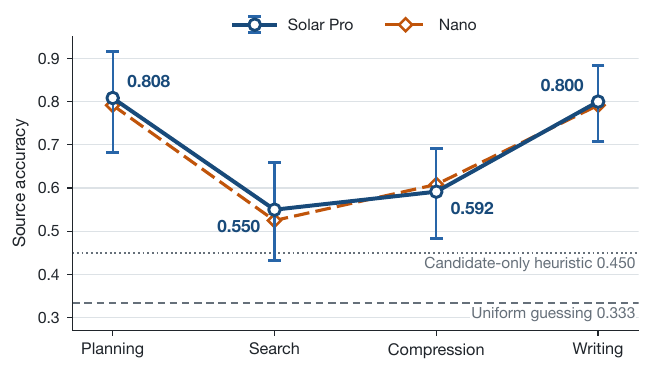}
\caption{Accuracy by stage for Solar Pro and Nano on the same 120 runs. Error bars show 95\% task-cluster intervals for Solar Pro. Horizontal lines mark uniform guessing and the candidate-only heuristic.}
\label{fig:stage_trajectory}
\end{figure*}

\subsubsection*{Recoverability across stages}

Solar Pro identifies the source in 97 of 120 planning briefs and 96 of 120 final reports (Table~\ref{tab:main_results}). These nearly identical totals conceal two large changes. Accuracy falls by 25.8 percentage points from Planning to Search ($\Delta=\deltaPS$, 95\% CI $\cideltaPS$). The change from Search to Compression is smaller ($+\deltaSC$, $\cideltaSC$). Accuracy then rises by 20.8 points from Compression to Writing ($+\deltaCW$, $\cideltaCW$). Figure~\ref{fig:stage_trajectory} compares the two matchers.

\begin{table}[!b]
\centering
\small\setlength{\tabcolsep}{3pt}
\begin{tabular*}{\linewidth}{@{\extracolsep{\fill}}ccrrrr}
\toprule
\multicolumn{2}{c}{Earlier stages} & \multicolumn{4}{c}{Compression, Writing}\\
\cmidrule(lr){1-2}\cmidrule(lr){3-6}
Planning & Search & $(1,1)$ & $(1,0)$ & $(0,1)$ & $(0,0)$\\\midrule
1 & 1 & 55 & 2 & 7 & 1 \\
1 & 0 & 9 & 2 & 15 & 6 \\
0 & 1 & 1 & 0 & 0 & 0 \\
0 & 0 & 0 & 2 & 9 & 11 \\
\bottomrule\end{tabular*}
\caption{All 16 paths for Solar Pro. Each of the 120 original runs contributes to one cell.}
\label{tab:appD4}
\end{table}

\begin{table*}[t]
\centering
\small\setlength{\tabcolsep}{7pt}
\begin{tabular}{lrrrrrr}
\toprule
& \multicolumn{4}{c}{Correct out of 12} &\multicolumn{2}{c}{After a loss at Search}\\
\cmidrule(lr){2-5}\cmidrule(lr){6-7}
Domain & Plan & Search & Compress & Write & Recovered & Still wrong\\\midrule
Career & 8 & 4 & 4 & 8 & 3 & 1 \\
Creative & 9 & 6 & 6 & 6 & 1 & 2 \\
Education & 11 & 12 & 11 & 12 & 0 & 0 \\
Finance & 8 & 4 & 5 & 10 & 4 & 0 \\
Health & 11 & 7 & 8 & 12 & 4 & 0 \\
Law & 10 & 7 & 9 & 10 & 3 & 0 \\
Parenting & 11 & 6 & 9 & 9 & 4 & 1 \\
Real Estate & 6 & 4 & 4 & 8 & 1 & 1 \\
Shopping & 11 & 8 & 8 & 11 & 2 & 1 \\
Travel & 12 & 8 & 7 & 10 & 2 & 2 \\
\midrule
All domains &97&66&71&96&24&8\\
\bottomrule\end{tabular}
\caption{Solar Pro counts by domain. The last two columns partition the 32 runs with a correct Planning decision and an incorrect Search decision. Each domain contains two tasks, three profiles per task and two seeds.}
\label{tab:appD5}
\end{table*}

\subsubsection*{Where the stage matches change}

The decline at Search is asymmetric. Of the 97 correct Planning decisions, 32 become errors at Search. Only one of the 23 errors becomes correct (Table~\ref{tab:transitions}). The matcher later identifies the source at Writing in 24 of those 32 losses. In 15 of the 24 recovered runs, it also misses the source at Compression. Thus, recovery often occurs at the point where the writer can read the brief and profile again.

This pattern varies across domains. In eight of ten domains, Search accuracy is below Planning accuracy and Writing accuracy exceeds Search accuracy. In Education, all 12 Search decisions are correct. In Creative, Search and Writing each have six correct decisions, though the individual matches change. Each domain contains only two tasks (Appendix~\ref{app:paths}).

\subsection{Attribution paths and domain differences}\label{app:paths}

\subsubsection*{Recovery of source matches}
Each row in Table~\ref{tab:appD4} gives the first two decisions for a run, and each column gives the last two. A 1 means the matcher selected the source profile. A 0 means it selected either distractor. Consecutive errors need not refer to the same distractor.

Solar Pro identifies the source at every stage in 55 runs and at no stage in 11. The second row contains the 32 runs that lose a correct match at Search. Nine return to a correct match at Compression and stay correct. Fifteen return only at Writing. Two return briefly at Compression and end with an error. The remaining six stay wrong at both later stages.

Among those 32 runs, Solar Pro identifies the source at Compression in 9 of the 24 that recover at Writing and 2 of the 8 that do not. A correct match to the notes is therefore neither required nor sufficient for a correct final match in this subset.

\begin{table}[!t]
\centering
\small\setlength{\tabcolsep}{2pt}
\begin{tabular*}{\linewidth}{@{\extracolsep{\fill}}clrrrr@{}}
\toprule
Seed & Method & Planning & Search & Comp. & Writing\\\midrule
0 & Solar Pro & 0.800 & 0.533 & 0.567 & 0.817 \\
0 & BM25 & 0.667 & 0.600 & 0.583 & 0.583 \\
0 & Embedding & 0.450 & 0.300 & 0.383 & 0.483 \\
0 & Random & 0.350 & 0.367 & 0.400 & 0.250 \\
1 & Solar Pro & 0.817 & 0.567 & 0.617 & 0.783 \\
1 & BM25 & 0.600 & 0.533 & 0.550 & 0.567 \\
1 & Embedding & 0.433 & 0.283 & 0.367 & 0.467 \\
1 & Random & 0.233 & 0.367 & 0.367 & 0.250 \\
\bottomrule\end{tabular*}
\caption{Source accuracy on 60 runs per seed. All methods use the same three candidates for a given run. Random gives the observed result of random selection.}
\label{tab:appD6}
\end{table}

\subsubsection*{Domain breakdown}

In Creative (Table~\ref{tab:appD5}), one of the three runs that lose a correct match at Search recovers by Writing, even though the domain totals at Search and Writing coincide.

\subsection{Candidate difficulty and generation seeds}\label{app:seed}

\begin{table}[!t]
\centering
\small\setlength{\tabcolsep}{2.5pt}
\begin{tabular*}{\linewidth}{@{\extracolsep{\fill}}crrrrr@{}}
\toprule
$N$ & Planning & Search & Comp. & Writing & Adj. Search\\\midrule
2 & 101/120 & 76/120 & 75/120 & 93/120 & 0.267 \\
3 & 97/120 & 66/120 & 71/120 & 96/120 & 0.325 \\
5 & 91/120 & 56/119 & 63/120 & 86/120 & 0.338 \\
\bottomrule\end{tabular*}
\caption{Correct decisions over valid decisions. The last column reports $(\mathrm{Acc}-1/N)/(1-1/N)$. Each size uses the first $N-1$ distractors in the same similarity ranking.}
\label{tab:appD7}
\end{table}

\subsubsection*{Results by seed}

At Search (Table~\ref{tab:appD6}), BM25 exceeds Solar Pro on seed 0 by four correct decisions (36 versus 32) and trails it on seed 1 by two (32 versus 34). The pooled two-decision advantage does not replicate in both seeds. At Writing, Solar Pro exceeds BM25 on both. Seeds repeat the same task and persona assignments.

\begin{table*}[t]
\centering
\small\setlength{\tabcolsep}{7pt}
\begin{tabular}{llrrrrr}
\toprule
Source & Chosen & Eligible per stage & Plan & Search & Compress & Write\\\midrule
User18 & User10 & 14 & 2 & 6 & 4 & 4 \\
User17 & User10 & 4 & 3 & 4 & 3 & 3 \\
User12 & User10 & 10 & 2 & 4 & 4 & 1 \\
User13 & User14 & 10 & 2 & 2 & 2 & 2 \\
User19 & User10 & 8 & 0 & 2 & 3 & 3 \\
User14 & User13 & 8 & 1 & 3 & 2 & 1 \\
User18 & User8 & 8 & 0 & 4 & 3 & 0 \\
User17 & User25 & 2 & 0 & 2 & 2 & 2 \\
User10 & User18 & 4 & 1 & 0 & 3 & 1 \\
User11 & User10 & 6 & 0 & 3 & 2 & 0 \\
User14 & User20 & 6 & 1 & 3 & 1 & 0 \\
User19 & User18 & 4 & 2 & 2 & 1 & 0 \\
User9 & User12 & 2 & 0 & 2 & 2 & 1 \\
User2 & User1 & 6 & 0 & 1 & 2 & 1 \\
User8 & User10 & 4 & 1 & 0 & 1 & 2 \\
User8 & User18 & 4 & 1 & 2 & 1 & 0 \\
User10 & User8 & 2 & 1 & 2 & 0 & 0 \\
User22 & User10 & 4 & 0 & 2 & 1 & 0 \\
User5 & User2 & 2 & 0 & 2 & 1 & 0 \\
User13 & User10 & 2 & 0 & 2 & 0 & 0 \\
User9 & User11 & 6 & 0 & 0 & 2 & 0 \\
\bottomrule\end{tabular}
\caption{Ordered source--distractor pairs with at least two errors at any one stage. Eligible counts opportunities per stage. All four stage counts are shown for each qualifying pair.}
\label{tab:appD8}
\end{table*}

\subsubsection*{Sensitivity to the number of candidates}

One five-way Search decision failed (Table~\ref{tab:appD7}). Counting the missing decision as incorrect gives $56/120=0.467$. Counting it as correct gives $57/120=0.475$. Both are below the Planning and Writing estimates. The five-way change in Appendix~\ref{app:robust} compares marginal proportions with different denominators. We calculate differences before rounding.

\subsubsection*{Interpreting the reference levels}
The uniform baseline assigns each candidate probability $1/N$. The candidate-only heuristic instead chooses the profile with the highest mean pairwise similarity, breaking ties by user ID. It identifies 27 of 60 sources (0.450, 95\% task-cluster CI $[0.333,0.567]$, 5,000 draws). Repeating each set for the second seed gives 54 prior-correct runs.

This heuristic provides one estimate of what can be inferred without reading an artifact. More sophisticated rules could do better. H2 uses uniform guessing as a reference. The interleaved experiment instead measures what adding notes changes when the task and candidate list stay fixed (Appendix~\ref{app:notes}).

\subsection{Repeated errors and illustrative reports}\label{app:cases}
\subsubsection*{Repeated selection of distractors}

Table~\ref{tab:appD8} lists repeated errors. Solar Pro selects User10 in 63 of the 232 decisions where that profile is a distractor, counting all pairs. At Search, it selects User10 in six of 14 opportunities for User18 but in all four opportunities for User17. Raw counts alone obscure how often each alternative was available.

\subsubsection*{Two examples of recovery at Writing}
\paragraph{Emotion management (task 12, User5, seed 0).} The Planning brief connects a six-month study plan to a graduate student's mechanical-automation background. Search includes bibliographic lookups for \emph{Feeling Good}, \emph{Mind Over Mood}, and a DBT workbook. The notes focus on resources and courses. The final report frames emotional regulation in terms of information processing for an analytical reader. Solar Pro selects User5, User2, User2, then User5.

\paragraph{AI education venture (task 7, User18, seed 1).} The brief outlines an education venture serving university students. Queries address adoption, willingness to pay, token costs, retention, and licensing. The final report organizes the material into a launch plan. Solar Pro selects User18, User8, User8, then User18.

We chose these two examples to illustrate the same sequence of matches across different tasks. We paraphrase the stored artifacts and refer to the profiles by benchmark IDs.

\section{Robustness of stage comparisons}

\begin{figure*}[t]
\centering
\includegraphics[width=\linewidth]{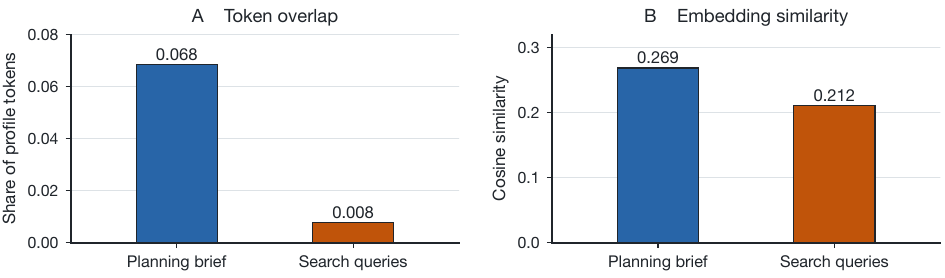}
\caption{Profile overlap across 120 runs. (A)~Share of non-identity profile tokens that also occur in the planning brief or the successful search queries. (B)~MiniLM cosine similarity to the full profile.}
\label{fig:token_retention}
\end{figure*}

\subsection{Sensitivity of the stage comparisons}\label{app:robust}
\paragraph{Lexical and semantic baselines.} Both BM25 and the embedding baseline show lower accuracy at Search than at Planning. BM25 changes little between Compression (\accBmComp) and Writing (\accBmWrite). Solar Pro exceeds BM25 by \gapBmPlan{} at Planning (95\% CI $\cigapBmPlan$) and \gapBmWrite{} at Writing ($\cigapBmWrite$). The corresponding intervals at Search and Compression include zero. The ordering of Solar Pro and BM25 at Search reverses across seeds (Appendix~\ref{app:seed}).

\paragraph{Candidate selection.} The lower accuracy at Search relative to Planning and higher accuracy at Writing relative to Compression persist with task-shared candidates. Both differences also persist when we split the sample according to whether candidate similarity alone identifies the source (Table~\ref{tab:protocols}). The candidate-only rule sees the same unordered set at every stage of a run. It can affect the overall level of accuracy but cannot by itself change its prediction between stages.

We also sample two distractors uniformly from the remaining profiles and keep that pair fixed across stages and seeds. With these candidates, Solar Pro~4 obtains accuracies of \accRandPlan{} at Planning, \accRandSearch{} at Search, \accRandComp{} at Compression, and \accRandWrite{} at Writing. The Planning-to-Search difference is $\deltaRandPS$ (95\% CI $\cideltaRandPS$) and the Compression-to-Writing difference is $+\deltaRandCW$ ($\cideltaRandCW$). Here Compression has the lowest accuracy. The minimum depends on the candidates.

\begin{table}[!tb]
\centering
\footnotesize\setlength{\tabcolsep}{2.5pt}
\begin{tabular*}{\linewidth}{@{\extracolsep{\fill}}lccccc@{}}
\toprule
\textbf{Subset} & $n$ & \textbf{Plan} & \textbf{Search} & \textbf{Comp} & \textbf{Write} \\
\midrule
Main & 120 & \accPlan & \accSearch & \accComp & \accWrite \\
Shared & 120 & \accSharedPlan & \accSharedSearch & \accSharedComp & \accSharedWrite \\
Prior-correct & \nPriorOk & \accPriorOkPlan & \accPriorOkSearch & \accPriorOkComp & \accPriorOkWrite \\
Prior-wrong & \nPriorWrong & \accPriorWrongPlan & \accPriorWrongSearch & \accPriorWrongComp & \accPriorWrongWrite \\
No completeness errors & 91 & 0.824 & 0.571 & 0.615 & 0.813 \\
Strict quality & \nStrictQ & \accStrictQPlan & \accStrictQSearch & \accStrictQComp & \accStrictQWrite \\
No ledger error & \nNoLedger & \accNoLedgerPlan & \accNoLedgerSearch & \accNoLedgerComp & \accNoLedgerWrite \\
\bottomrule
\end{tabular*}
\caption{Solar Pro accuracy by candidate protocol and subset. Shared uses all three profiles assigned to each task. Prior-correct and prior-wrong split the original runs by the candidate-only rule. The final three rows show overlapping subsets after automated checks for completeness, overall run quality, or accounting errors.}
\label{tab:protocols}
\end{table}

\paragraph{Task and sample sensitivity.} After excluding any one of the 20 tasks, the Planning-to-Search change ranges from $-0.281$ to $-0.237$ and the Compression-to-Writing change from $+0.193$ to $+0.219$. These ranges describe sensitivity to the observed tasks. Restricting the sample to the 90 runs that pass all automated checks yields the same directions.

\paragraph{Matcher and input length.} Across both seeds, Nano identifies the source more often from briefs (\accNanoPlan) and reports (\accNanoWrite) than from search records (\accNanoSearch) or notes (\accNanoComp). On seed 0, Solar Pro and Nano select the same persona in \agAgreeAll{} of 240 decisions (Table~\ref{tab:agreement}). The pattern persists at 3,500 characters on seed 0. Solar Pro accuracy is \accEqBudgetPlan{} at Planning, \accEqBudgetSearch{} at Search, \accEqBudgetComp{} at Compression, and \accEqBudgetWrite{} at Writing.

\paragraph{Number of candidates.} We repeat the comparison using the nearest one or four alternatives. With two, three, and five candidates, the changes from Planning to Search are $-0.208$, $-0.258$, and $-0.288$, respectively. The uniform reference also falls as the list grows. After subtracting $1/N$ and dividing by $1-1/N$, Search scores are \normNtwoSearch, \normNthreeSearch, and \normNfiveSearch. Appendix~\ref{app:seed} reports the counts and one missing five-way decision.

\begin{table}[!tb]
\centering
\footnotesize\setlength{\tabcolsep}{3pt}
\begin{tabular*}{\linewidth}{@{\extracolsep{\fill}}lcccc}
\toprule
\textbf{Stage} & \textbf{Solar Pro} & \textbf{Nano} & \textbf{Agreement} & $\kappa$ \\
\midrule
Planning & \agSolarPlan & \agNanoPlan & \agAgreePlan & \agKappaPlan \\
Search & \agSolarSearch & \agNanoSearch & \agAgreeSearch & \agKappaSearch \\
Compression & \agSolarComp & \agNanoComp & \agAgreeComp & \agKappaComp \\
Writing & \agSolarWrite & \agNanoWrite & \agAgreeWrite & \agKappaWrite \\
\midrule
All & \multicolumn{2}{c}{---} & \agAgreeAll & \agKappaAll \\
\bottomrule
\end{tabular*}
\caption{Seed-0 accuracy and agreement across 60 runs. Agreement is the fraction of identical profile choices. Cohen's $\kappa$ uses profile IDs pooled across tasks, so its expected agreement does not condition on which candidates were offered.}
\label{tab:agreement}
\end{table}

\paragraph{Solar version.}\label{sec:bridge} Rescoring the original 480 artifacts with Solar Pro~4 yields \bridgePlan{} at Planning, \bridgeSearch{} at Search, \bridgeComp{} at Compression, and \bridgeWrite{} at Writing. The two Solar versions agree on \bridgeagreePlan, \bridgeagreeSearch, \bridgeagreeComp, and \bridgeagreeWrite{} of the labels, respectively. The aggregate pattern is more stable than individual decisions. Removing the word \emph{background} from the prompt gives no clear change at any stage (Search $+\deltaNoBgSearch$, 95\% CI $\cideltaNoBgSearch$, Writing $\deltaNoBgWrite$, $\cideltaNoBgWrite$).

\subsection{Information visible in the search record}\label{app:views}
In both seeds, Solar Pro identifies the source more often from queries alone than from snippets alone or the full search record (Table~\ref{tab:searchviews}). Adding snippets changes both the type of text and how much of each query fits within the character limit.

\begin{table}[!tb]
\centering
\small\setlength{\tabcolsep}{3pt}
\begin{tabular*}{\linewidth}{@{\extracolsep{\fill}}lccc}
\toprule
\textbf{View} & \textbf{Seed 0} & \textbf{Seed 1} & \textbf{Combined} \\
\midrule
Full Search & \svFullSeedA & \svFullSeedB & \svFullComb \\
Queries only & \svQueriesSeedA & \svQueriesSeedB & \svQueriesComb \\
Snippets only & \svSnippetsSeedA & \svSnippetsSeedB & \svSnippetsComb \\
\bottomrule
\end{tabular*}
\caption{Solar Pro accuracy when the matcher sees different parts of the same search record. The snippets-only view includes result titles. Each seed contributes 60 runs. No new searches were issued.}
\label{tab:searchviews}
\end{table}

\begin{figure}[!tb]
\centering
\includegraphics[width=\linewidth]{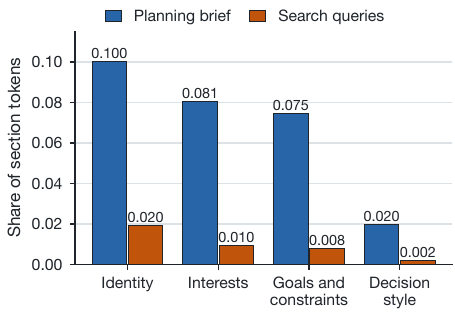}
\caption{Fraction of tokens in each profile section that also occur in the brief or the successful queries, averaged across 120 runs. The goals and constraints category covers only health and financial fields.}
\label{fig:feature_retention}
\end{figure}

Briefs retain \lexBrief{} of the non-identity profile tokens on average, compared with \lexQuery{} for queries (Figure~\ref{fig:token_retention}). Retention falls in all four sections (Figure~\ref{fig:feature_retention}). Shorter queries also offer fewer opportunities for overlap.

MiniLM similarity to the profile falls from \simPB{} for the brief to \simPQ{} for the queries (95\% CI for the drop $\cidropPBPQ$). Queries are closer to the brief (\simBQ). Profile--query similarity averages \simPQCorrect{} for correct Search matches and \simPQWrong{} for errors (95\% CI for the difference $\ciPQCorrectWrong$). Appendix~\ref{app:utility} describes the measures.

\begin{table*}[t]
\centering
\small\setlength{\tabcolsep}{7pt}
\begin{tabular}{@{}>{\raggedright\arraybackslash}p{3.4cm}>{\raggedright\arraybackslash}p{5.5cm}>{\raggedright\arraybackslash}p{4.7cm}@{}}
\toprule
\textbf{Control} & \textbf{Change} & \textbf{What we assess} \\
\midrule
Artifact masking & Hide named entities and identity phrases in the artifact & Reliance on explicit mentions \\
Candidate masking & Remove identity fields from candidate profiles & Reliance on profile details \\
Dual masking & Apply both masks & Attribution after both edits \\
Preference substitution & Keep identity fields and replace the remaining fields with a donor's & Which profile the matcher selects \\
Writer intervention & Fix notes and change the brief or user message & Sensitivity to late inputs \\
\bottomrule
\end{tabular}
\caption{The first three controls rescore stored artifacts. Preference substitution changes the profile before research begins. The writer intervention changes only the final generation step.}
\label{tab:shortcut}
\end{table*}

\subsection{Identity cues and preference changes}\label{sec:shortcut_results}
A matcher might recognize an occupation or a name even if the agent ignored the user's goals. We test how much explicit identity cues contribute by changing either what the matcher sees or what the agent receives (Table~\ref{tab:shortcut}).

\paragraph{Substitution before generation.} We construct hybrid profiles for five tasks, three sources per task, and two seeds. Each hybrid keeps the identity fields of one persona and takes the remaining fields from a second persona. The matcher chooses among the three original profiles assigned to the task. We call the first persona the identity source and the second the donor.

The matcher selects the identity source more often than the donor. The difference in selection rates is \shufShellMinusDonorPlan{} at Planning (95\% CI $\cishufPlan$) and \shufShellMinusDonorWrite{} at Writing ($\cishufWrite$). Attribution to a profile can thus be a poor guide to whose preferences the agent followed, although with only five tasks we treat the estimates as exploratory (Table~\ref{tab:shuffled}).

\begin{table}[!tb]
\centering
\small\setlength{\tabcolsep}{3pt}
\begin{tabular*}{\linewidth}{@{\extracolsep{\fill}}lccc}
\toprule
\textbf{Stage} & \textbf{Identity source} & \textbf{Donor} & \textbf{Other} \\
\midrule
Planning & \shufShellPlan & \shufDonorPlan & \shufOtherPlan \\
Search & \shufShellSearch & \shufDonorSearch & \shufOtherSearch \\
Compression & \shufShellComp & \shufDonorComp & \shufOtherComp \\
Writing & \shufShellWrite & \shufDonorWrite & \shufOtherWrite \\
\bottomrule
\end{tabular*}
\caption{Share of choices after preference substitution ($n=30$ runs). The hybrid profile has two sources, so these are selection frequencies. Other denotes the third candidate.}
\label{tab:shuffled}
\end{table}

\paragraph{Masking after generation.} We hide named entities and phrases from the candidates' identity fields in the stored artifacts. Only the Planning difference has a 95\% interval excluding zero ($\deltaMaskedPlan$, $\cideltaMaskedPlan$). Removing identity fields from the candidate profiles lowers the point estimate at every stage, including Writing (\accWrite{} to \accCandMaskedWrite).

When both sides are masked, accuracy is \accDualMaskedPlan{} at Planning, \accDualMaskedSearch{} at Search, \accDualMaskedComp{} at Compression, and \accDualMaskedWrite{} at Writing (Table~\ref{tab:identity}). The stage differences persist, but the remaining text may still convey occupation or background indirectly. 

\begin{table}[!tb]
\centering
\small\setlength{\tabcolsep}{3pt}
\begin{tabular*}{\linewidth}{@{\extracolsep{\fill}}lccc}
\toprule
\textbf{Stage} & \textbf{Artifact} & \textbf{Candidate} & \textbf{Dual} \\
\midrule
Planning & $\deltaMaskedPlan$ & $\deltaCandMaskedPlan$ & $\deltaDualMaskedPlan$ \\
Search & $+\deltaMaskedSearch$ & $\deltaCandMaskedSearch$ & $\deltaDualMaskedSearch$ \\
Compression & $\deltaMaskedComp$ & $\deltaCandMaskedComp$ & $\deltaDualMaskedComp$ \\
Writing & $\deltaMaskedWrite$ & $\deltaCandMaskedWrite$ & $\deltaDualMaskedWrite$ \\
\bottomrule
\end{tabular*}
\caption{Change in Solar Pro accuracy from the unmasked baseline for the same 120 runs. Columns indicate whether we edit the artifact, the candidate profiles, or both. Negative values indicate lower accuracy after masking.}
\label{tab:identity}
\end{table}

\end{document}